\documentclass[letterpaper]{article} 
\usepackage{aaai2027}  
\usepackage[hyphens]{url}  
\usepackage{graphicx} 
\usepackage{natbib}  
\usepackage{caption} 
\usepackage{algorithm}

\usepackage{newfloat}
\usepackage{listings}
\DeclareCaptionStyle{ruled}{labelfont=normalfont,labelsep=colon,strut=off} 
\floatstyle{ruled}
\newfloat{listing}{tb}{lst}{}
\floatname{listing}{Listing}

\usepackage{amsthm}
\usepackage{amssymb}
\usepackage{booktabs}
\usepackage{amsmath}
\usepackage{xspace}
\usepackage{multirow}
\usepackage{makecell}

\newcommand{\method}{\textsc{EPiC}\xspace}

\newtheorem{theorem}{Theorem}
\newtheorem{corollary}[theorem]{Corollary}
\newtheorem{proposition}[theorem]{Proposition}

\title{Force-Field-Aligned Equivariant Path Complex Neural Networks for Learning  Interatomic Potentials}
\author{
    Long D. Nguyen\textsuperscript{\rm 1},
    Cuong M. Pham\textsuperscript{\rm 1},
    Kelin Xia\textsuperscript{\rm 2},
    Binh P. Nguyen\textsuperscript{\rm 1}\corresponding
}

\affiliations{
    \textsuperscript{\rm 1}School of Mathematics and Statistics, Victoria University of Wellington, New Zealand\\
    \textsuperscript{\rm 2}School of Physical and Mathematical Sciences, Nanyang Technological University, Singapore\\
    duylong.nguyen@vuw.ac.nz, cuong.pham@vuw.ac.nz,
    xiakelin@ntu.edu.sg, binh.p.nguyen@vuw.ac.nz
}

\begin{document}

\maketitle

\begin{abstract}
Graph neural networks naturally model pairwise interactions but do not
explicitly represent the hierarchy of many-body configurations underlying
molecular force fields. Topological deep learning provides higher-order computational domains,
but molecular path complex models mainly target invariant prediction,
while general equivariant frameworks lack force-field-specific path
relations. We introduce \method, a force-field-aligned
\(\mathrm{E}(3)\)-equivariant path complex architecture for molecular
energy, force, and future position prediction. \method lifts a molecular
configuration into rank-\(0\) atoms, rank-\(1\) local pairs, rank-\(2\)
angle paths, and rank-\(3\) torsion paths, and equips them with typed
relations that explicitly encode pairwise, angular, proper-torsion,
improper-torsion, selected five-body, and cross-rank interactions.
Relation-specific invariant geometry is integrated with path complex
message passing, while equivariant coordinate updates preserve
translation, rotation, and reflection symmetries. The resulting backbone
supports invariant energy prediction with conservative forces and direct
equivariant position prediction. We establish the
permutation and \(\mathrm{E}(3)\) symmetry properties of \method and
characterize the primitive interaction orders induced by its typed path
relations. Experiments on MD17, rMD17, chemically diverse force field
benchmarks, and molecular future position prediction demonstrate competitive
performance, highlighting the benefit of making
interaction order, atom roles, and geometric context explicit within a
unified higher-order representation.
\end{abstract}


\section{Introduction}
\label{sec:introduction}

Machine learning interatomic potentials (force fields) provide a practical alternative
to expensive electronic-structure calculations by approaching
quantum-mechanical accuracy at substantially lower computational
cost~\cite{batatia2022mace,wang2023quinnet,aykent2025gotennet}.
Geometric deep learning has become a central design paradigm in this
area, using physically motivated geometric priors to improve data
efficiency and predictive accuracy~\cite{Batzner2022}. Early models
relied primarily on pairwise distances~\cite{schutt2017schnet}, whereas
later directional and equivariant architectures incorporated angles,
torsions, vector features, spherical harmonics, and tensor products
\cite{dimenet,klicpera2021gemnet,frank2022so3krates,
liu2022spherical,Batzner2022,aykent2025gotennet}. Despite this progress,
most methods still operate on atom-centered graphs, where higher-order
interactions are recovered through repeated pairwise propagation or
handled by separate geometric modules. Recent work has demonstrated the importance of explicitly modeling
interaction order. MACE~\cite{batatia2022mace} constructs higher-body
equivariant messages and shows that increasing local body order can
reduce the required message-passing depth, while
QuinNet~\cite{wang2023quinnet} explicitly models three-, four-, and
five-body interaction topologies. Nevertheless, these methods retain an
underlying pairwise graph rather than representing the
interaction hierarchy as the computational domain itself.

Classical molecular force fields suggest a natural organization for such
a domain: pairwise, angular, proper-torsion, improper-torsion, and
higher-body terms are associated with local atomic configurations of
increasing order~\cite{Cornell1996}. Ordinary graphs do not preserve this
hierarchy explicitly; atoms and pairwise edges are native objects,
whereas angles, torsions, and relations among them must be reconstructed
inside message functions. Consequently, interaction order, atom role,
geometric context, and cross-order information flow remain implicit. We
refer to a representation as \emph{force-field-aligned} when its
computational entities, relation types, and geometric descriptors are
organized according to this interaction hierarchy.

Topological deep learning provides a suitable abstraction by placing
learnable states on entities of multiple ranks and propagating
information through incidence and adjacency
relations~\cite{battiloro2025etnn}. Path complexes~\cite{pathcomplex} are
particularly natural for molecular systems because ordered paths
directly represent atom pairs, three-atom chains, and four-atom chains.
However, existing path complex networks mainly target invariant
molecular property prediction~\cite{li2024pcnn}, while general
equivariant topological architectures do not specialize their
higher-order structure to the interaction semantics of molecular force
fields.

We introduce \method, an \(\mathrm{E}(3)\)-equivariant path complex
architecture that realizes molecular learning on an explicit
force-field-aligned higher-order domain. \method lifts each molecular
configuration into rank-\(0\) atoms, rank-\(1\) local pairs, rank-\(2\)
angle paths, and rank-\(3\) torsion paths. Its central innovation is a
typed relation hierarchy over these paths: same-rank relations encode
pairwise, angular, proper-torsion, improper-torsion, and selected
five-body interaction topologies, while cross-rank incidence relations
propagate information between consecutive interaction orders. Thus,
\method does not merely append higher-order features to an atom graph;
it makes molecular many-body structure the organizing principle of the
network.
This formulation yields a unified topological factorization of
molecular interactions in which interaction order, atom role, geometric
context, and cross-order information flow are represented explicitly
within one heterogeneous message-passing language. The same backbone supports invariant energy prediction and equivariant
transformations of atomic positions and velocities, demonstrating that
the proposed representation naturally accommodates both scalar and
geometric molecular targets.

\noindent \textbf{Contributions. }Our main contributions are:
\begin{itemize}
    \item We introduce \method, the first force-field-aligned
    equivariant path complex architecture that organizes atoms, local
    pairs, angle paths, and torsion paths within a unified higher-order molecular representation.

    \item We formulate a typed relation hierarchy that unifies
    pairwise, angular, proper- and improper-torsion, and selected
    five-body interaction topologies in one message-passing framework.

    \item We provide an explicit topological factorization of molecular
    many-body interactions, making interaction order, geometric role,
    and information flow across path ranks native components of the
    architecture rather than implicit consequences of pairwise
    propagation.

    \item We establish the relevant permutation and \(\mathrm{E}(3)\)  symmetry
    properties and characterize the primitive interaction orders induced
    by the typed path relations.

    \item We evaluate \method on molecular energy and force benchmarks
    spanning small and chemically diverse systems, together with future atomic position prediction, demonstrating the effectiveness of force-field-aligned path interactions across
    different molecular learning tasks.
\end{itemize}

\section{Related Work}
\label{sec:related}

\paragraph{GNN-Based Interatomic Potentials.}
Graph neural interatomic potentials learn molecular energies and atomic forces,
which are numerically integrated to generate trajectories. SchNet~\cite{schutt2017schnet} predicts
invariant energies from interatomic distances and derives conservative forces by
differentiation. DimeNet~\cite{gasteiger_dimenet_2020} and DimeNet++~\cite{gasteiger_dimenetpp_2020} add directional message passing with bond
angles, while SphereNet~\cite{liu2022spherical} and GemNet~\cite{klicpera2021gemnet} further incorporate torsional and dihedral
geometry. Equivariant models such as PaiNN~\cite{schutt2021equivariant} preserve directional information through vector features. More recent methods increase many-body expressivity: MACE~\cite{batatia2022mace} uses higher-body atomic-cluster expansions, ViSNet~\cite{Wang2024} captures angular,
dihedral, and improper-torsion interactions through vector--scalar operations,
and QuinNet~\cite{wang2023quinnet} explicitly models up to five-body interaction topologies. GotenNet~\cite{aykent2025gotennet}
and SO3KRATES~\cite{frank2022so3krates} further improve efficiency and non-local modeling with high-degree
features, tensor refinement, and spherical attention.

\paragraph{Topological Deep Learning.}
Topological neural networks extend graph message passing beyond pairwise node relations by organizing higher-order entities across multiple ranks. Early approaches, such as Message Passing Simplicial Networks~\cite{bodnarMPSN}, operate on simplicial
complexes, where vertices, edges, triangles, and higher-dimensional simplices interact through incidence and adjacency relations. Path Complex models~\cite{truong2024paths} instead use elementary paths, which occur naturally in connected graphs, as higher-order
computational units. In particular, Path Complex Neural Networks~\cite{li2024pcnn} lift graphs into path complexes, propagate information through boundary, coboundary, and adjacency relations, and assign physical meaning to path ranks corresponding to pairwise, angular, and dihedral interactions.
A parallel line of work incorporates Euclidean symmetry into topological message passing. \(\mathrm{E}(n)\)-Equivariant Message Passing Simplicial Networks~\cite{eijkelboom23a} condition simplicial messages on geometric invariants, such as simplex volumes and relative geometric quantities, while preserving equivariance in coordinate updates. \(\mathrm{E}(n)\)-Equivariant Message Passing Cellular Networks~\cite{kovac-24a} extend this idea to cellular complexes, which naturally represent non-simplicial structures such as polygonal rings. SE3Set \citep{wu2025seset} extends equivariant message passing to molecular hypergraphs, representing chemical fragments as hyperedges to capture higher-order interactions. More generally, \(\mathrm{E}(n)\)-Equivariant Topological Neural Networks~\cite{battiloro2025etnn} operate on combinatorial complexes encompassing graphs, simplicial, path, and cell complexes, as well as hypergraphs, enabling updating higher-rank cell features using relation-specific geometric invariants.

\paragraph{Positioning of \method.}
Despite growing interest in topological deep learning, its use for molecular force field learning and geometric state prediction remains underdeveloped. Existing methods leave a clear representational gap.
General \(\mathrm{E}(n)\)-Equivariant Topological Neural Networks~\cite{battiloro2025etnn} use generic
higher-order complexes and geometric relations without aligning them
with the interaction hierarchy of molecular force fields. Conversely,
Path Complex Neural Networks~\cite{li2024pcnn} naturally represent molecular many-body
configurations across path ranks, but mainly target invariant property
prediction and do not explicitly separate interaction-specific
same-rank relations.

\method bridges this gap with a force-field-aligned
\(\mathrm{E}(3)\)-equivariant path complex whose ranks represent atoms,
pairs, angles, and torsions, and whose typed relations explicitly encode
pairwise, angular, proper- and improper-torsion, and selected
five-body interactions. Unlike prior approaches that either
apply generic equivariant message passing to higher-order complexes or
attach specialized many-body modules to an atom graph, \method provides
a unified path complex language in which interaction order, geometric
role, and cross-rank information flow are represented explicitly. This
same architecture supports both molecular force field learning and atomic
state prediction.

\section{Preliminaries}
\label{sec:preliminaries}
\paragraph{Path Complex.}Path complexes were originally introduced for directed graphs and finite sets, together with path homology for extracting intrinsic topological information from such structures~\cite{pathcomplex}. Let \(G=(V,E)\) be a simple undirected graph. A \(k\)-path is an ordered
sequence of \(k+1\) distinct vertices
\(\sigma=(v_0,v_1,\ldots,v_k)\)
such that \((v_{i-1},v_i)\in E\) for every \(i=1,\ldots,k\). Its rank is
\(\operatorname{rk}(\sigma)=k\), so \(k\)-path and rank-\(k\) path are
equivalent terms. We identify each path with its reversal,
\((v_0,\ldots,v_k)\sim(v_k,\ldots,v_0)\).
A path complex \(\mathcal{P}=\{\mathcal{P}_k\}_{k\geq 0}\) is a collection
of allowed paths that is closed under endpoint truncation: if
\(\sigma=(v_0,\ldots,v_k)\in\mathcal{P}_k\), then
\((v_0,\ldots,v_{k-1})\) and \((v_1,\ldots,v_k)\) belong to
\(\mathcal{P}_{k-1}\).

\paragraph{Neighborhood Relations.}For a \(k\)-path \(\sigma\), its boundary and coboundary neighborhoods are
defined as
\[
\mathcal{B}(\sigma)
=
\{\tau\in\mathcal{P}_{k-1}:\tau\prec\sigma\},
\mathcal{C}(\sigma)
=
\{\tau\in\mathcal{P}_{k+1}:\sigma\prec\tau\},
\]
where \(\tau\prec\sigma\) indicates that \(\tau\) is obtained by removing
one endpoint from \(\sigma\). Two distinct \(k\)-paths are lower adjacent if they
share a common \((k-1)\)-path and upper adjacent if they are both faces of
a common \((k+1)\)-path:
\[
\mathcal{N}_{\downarrow}(\sigma)
=
\big\{
\tau\in\mathcal{P}_k\setminus\{\sigma\}:
\mathcal{B}(\sigma)\cap\mathcal{B}(\tau)\neq\varnothing
\big\},
\]
\[
\mathcal{N}_{\uparrow}(\sigma)
=
\big\{
\tau\in\mathcal{P}_k\setminus\{\sigma\}:
\mathcal{C}(\sigma)\cap\mathcal{C}(\tau)\neq\varnothing
\big\}.
\]
These relations support message passing both across path ranks through
boundary and coboundary neighborhoods and within the same rank through
lower and upper adjacencies.

\paragraph{Group Equivariance and Euclidean Symmetry.}
Let a group \(\mathcal G\) act on the input and output spaces
\(\mathcal X\) and \(\mathcal Y\) through transformations
\(\rho_{\mathcal X}(g)\) and \(\rho_{\mathcal Y}(g)\), respectively.
A function \(f:\mathcal X\rightarrow\mathcal Y\) is
\(\mathcal G\)-equivariant if
\(f(\rho_{\mathcal X}(g)x)=\rho_{\mathcal Y}(g)f(x)\)
for all \(x\in\mathcal X\) and \(g\in\mathcal G\). It is
\(\mathcal G\)-invariant if
\(f(\rho_{\mathcal X}(g)x)=f(x)\).
For molecular systems, we consider the Euclidean group \(\mathrm{E}(3)\).
A transformation \(g=(\mathbf Q,\mathbf a)\in \mathrm{E}(3)\), where
\(\mathbf Q\in \mathrm{O}(3)\) is a rotation or reflection and
\(\mathbf a\in\mathbb R^3\) is a translation, acts on atomic positions
and velocities as
\(\mathbf r_i\mapsto\mathbf Q\mathbf r_i+\mathbf a\) and
\(\mathbf v_i\mapsto\mathbf Q\mathbf v_i\). Thus, energies are invariant, whereas forces, velocities, and
displacements transform equivariantly under \(\mathbf Q\):
\(E_\theta(\mathbf Q\mathbf R+\mathbf a)=E_\theta(\mathbf R)\)
and
\(\mathbf y_\theta(\mathbf Q\mathbf R+\mathbf a)
=\mathbf Q\mathbf y_\theta(\mathbf R)\)
for force or displacement outputs. Absolute position predictions satisfy
\(\widehat{\mathbf R}_\theta(\mathbf Q\mathbf R+\mathbf a,\mathbf Q\mathbf V)
=\mathbf Q\widehat{\mathbf R}_\theta(\mathbf R,\mathbf V)+\mathbf a\).

\section{Equivariant Path Complex Neural Network}
\label{sec:method}

\begin{figure*}[!ht]
\centering
\includegraphics[width=0.8\linewidth]{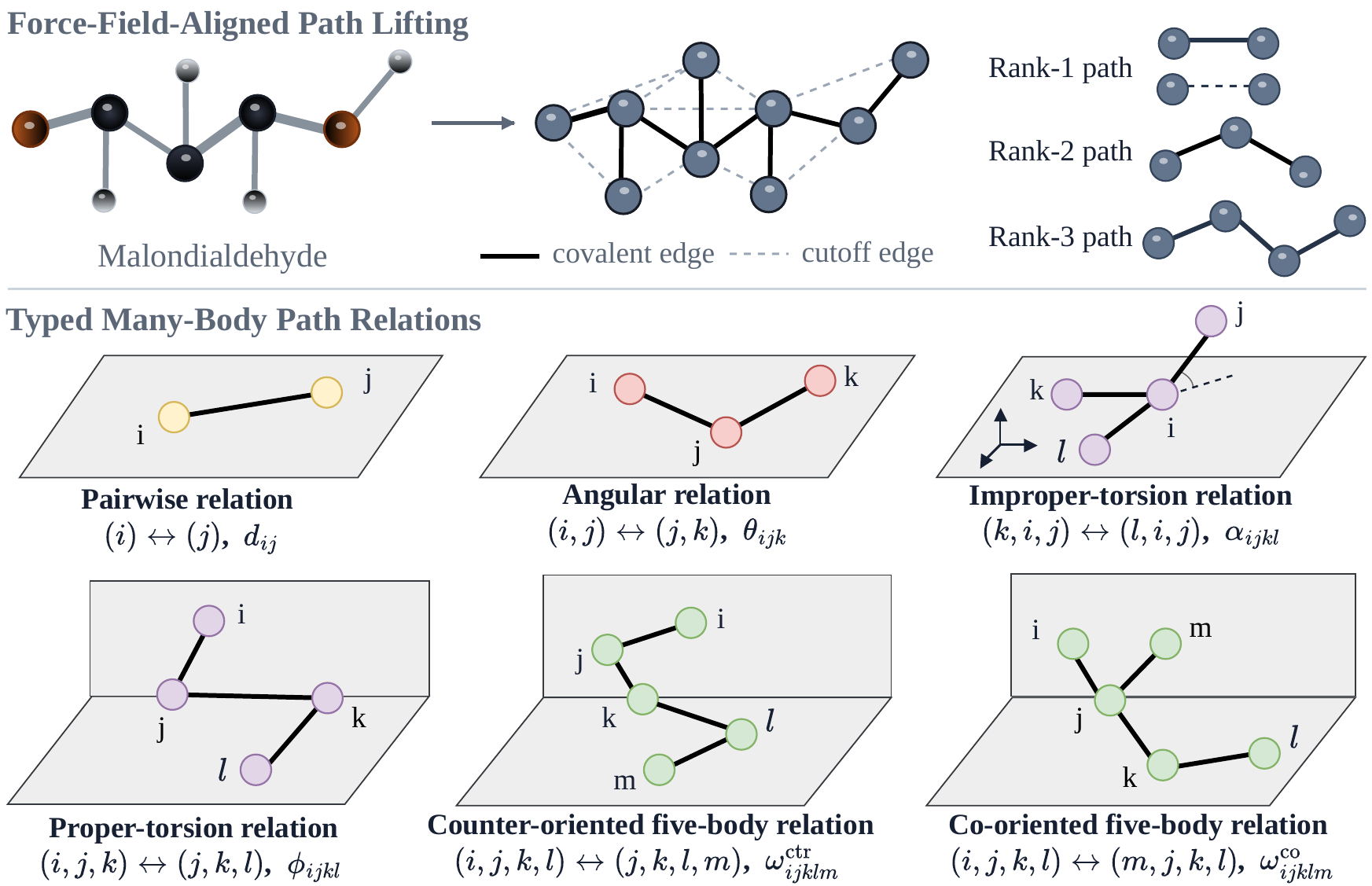}
\caption{
Overview of \method. Top: the molecular graph is lifted into a path
complex with rank-\(1\) covalent and cutoff-induced pairs and
covalent rank-\(2\) and rank-\(3\) paths. Bottom: typed same-rank
relations encode \(d_{ij}\), \(\theta_{ijk}\), proper/improper torsions
\(\phi_{ijkl}\) and \(\alpha_{ijkl}\), and counter-/co-oriented
five-body angles \(\omega_{ijklm}^{\mathrm{ctr}}\) and
\(\omega_{ijklm}^{\mathrm{co}}\). The corresponding relations are
\(\operatorname{adj}_{0,0,1}\),
\(\operatorname{adj}_{1,1,0}\),
\(\operatorname{adj}_{1,1,2}\),
\(\operatorname{adj}_{2,2,1}\),
\(\operatorname{adj}_{2,2,3}\), and
\(\operatorname{adj}_{3,3,2}\).
}
\label{fig:overview}
\end{figure*}

\subsection{Force-Field-Aligned Path Lifting}

Given a molecular configuration with atomic types
\(\mathbf Z=(z_1,\ldots,z_N)\), coordinates
\(\mathbf R=(\mathbf r_1,\ldots,\mathbf r_N)\), optional velocities
\(\mathbf V=(\mathbf v_1,\ldots,\mathbf v_N)\), and covalent bonds
\(\mathcal E_{\mathrm{bond}}\), \method lifts the molecular graph into a
path complex
\(\mathcal P=\bigcup_{r=0}^{3}\mathcal P_r\) of maximum rank \(3\), where \(\operatorname{rk}(\sigma)=k\) if
\(\sigma\in\mathcal P_k\).
Rank-\(0\), rank-\(1\), rank-\(2\), and rank-\(3\) paths represent
atoms, local atom pairs, angle paths, and torsion paths, respectively.
Local pairs include both covalent bonds and non-bonded interactions
within a cutoff radius $r_{\mathrm{cut}}$, whereas higher-rank paths are constructed only
from consecutive covalent bonds. This preserves the interaction
hierarchy of classical force fields while avoiding the combinatorial
growth that would result from lifting the full cutoff graph.

Each path \(\sigma\in\mathcal P_r\) is initialized by a rank-specific
encoder,
$\mathbf h_\sigma^{(0)}
=
\Phi_r(\sigma;\mathbf Z,\mathbf R),$ with
$r=\operatorname{rk}(\sigma),$
using path-reversal-consistent and
\(\mathrm{E}(3)\)-invariant geometric descriptors. Rank-\(0\) states
encode atomic attributes, while higher ranks progressively incorporate
pairwise, angular, torsional, area, and volume information. The resulting
path states are invariant to Euclidean transformations and transform
consistently under atom relabeling. Detailed rank-wise feature constructions are
provided in Appendix~B.4, and their symmetry
properties are established in Section~\ref{sec:theoretical_analysis}.

\subsection{Typed Many-Body Path Relations}
\label{sec:typed_relations}

The central contribution of \method is to encode this interaction
hierarchy as typed relations between paths, rather than reconstructing
each many-body configuration within separate atom-level message
functions. For \(\sigma,\tau\in\mathcal P_k\),
\(\operatorname{adj}_{k,k,q}\) denotes a same-rank relation mediated by a
shared or common rank-\(q\) path. Each relation type jointly specifies the
interaction topology, participating atom roles, and geometric encoder.
Accordingly, pairwise, angular, proper-, improper-torsion, and
selected five-body interactions are represented within a single
heterogeneous path complex domain.

Let \(\mathbf r_{ij}=\mathbf r_j-\mathbf r_i\) and
\(d_{ij}=\lVert\mathbf r_{ij}\rVert_2\). Each same-rank relation
\(\rho\) between \(\sigma\) and \(\tau\) is assigned an
\(\mathrm{E}(3)\)-invariant geometric descriptor
\(\mathbf g_{\sigma,\tau}^{\rho}\), computed from the atoms in
\(\sigma\cup\tau\). Canonical path orderings are used only for exposition:
the resulting descriptors are invariant to reflection and unchanged by
reversing either stored path, as established in
Section~\ref{sec:theoretical_analysis}. The complete same-rank relations are summarized in Table~\ref{tab:relations}. 

\begin{table}[t]
\centering
\small
\setlength{\tabcolsep}{3.5pt}
\begin{tabular}{llll}
\toprule
Relation & Order & Geometry & Interpretation \\
\midrule
\(\operatorname{adj}_{0,0,1}\)
& \(2\) & \(d_{ij}\) & pairwise \\

\(\operatorname{adj}_{1,1,0}\)
& \(3\) & \(\theta_{ijk}\) & shared-atom angle \\

\(\operatorname{adj}_{1,1,2}\)
& \(3\)
& \(\theta_{ijk}\)
& coface-conditioned angle \\

\(\operatorname{adj}_{2,2,1}\)
& \(4\) & \(\phi_{ijkl}\) or \(\alpha_{ijkl}\)
& proper/improper \\

\(\operatorname{adj}_{2,2,3}\)
& \(4\) & \(\phi_{ijkl}\) & torsion-path coface \\

\(\operatorname{adj}_{3,3,2}\)
& \(5\) & \(\omega_{ijklm}\)
& co-/counter-oriented \\
\bottomrule
\end{tabular}
\caption{Force-field-aligned same-rank relations and their primitive
interaction orders in \method.}
\label{tab:relations}
\end{table}

\paragraph{Pairwise and angular relations.}
The relation \(\operatorname{adj}_{0,0,1}\) connects two atoms through a
rank-\(1\) pair path and uses the interatomic distance \(d_{ij}\).
Because \(\mathcal P_1\) contains both covalent bonds and cutoff-induced
pairs, this relation covers local bonded and non-bonded interactions.

For two rank-\(1\) paths sharing an atom, e.g.,
\(\sigma=(i,j)\) and \(\tau=(j,k)\),
\(\operatorname{adj}_{1,1,0}\) resolves the shared center \(j\) and the
two free endpoints \(i\) and \(k\). Its invariant angular geometry is
\begin{equation}
c_\theta
=
\frac{
\mathbf r_{ji}^{\top}\mathbf r_{jk}
}{
\lVert\mathbf r_{ji}\rVert_2
\lVert\mathbf r_{jk}\rVert_2
},
\qquad
s_\theta
=
\sqrt{1-c_\theta^2}.
\label{eq:angle_geometry}
\end{equation}
The upper relation \(\operatorname{adj}_{1,1,2}\) couples
rank-\(1\) paths associated with a common rank-\(2\) mediator
\(\upsilon=(i,j,k)\) and uses the central angle
\(\theta(\upsilon)=\theta_{ijk}\) as a coface-level invariant descriptor.
Thus, \(\operatorname{adj}_{1,1,0}\) and
\(\operatorname{adj}_{1,1,2}\) may use the same angular variable but
encode distinct lower- and upper-adjacency semantics.

\paragraph{Proper and improper four-body relations.}
Two rank-\(2\) paths can interact through either a shared rank-\(1\)
path, \(\operatorname{adj}_{2,2,1}\), or a common rank-\(3\) coface,
\(\operatorname{adj}_{2,2,3}\). When their atom roles form a chain,
e.g., \((i,j,k)\) and \((j,k,l)\), both relations induce the proper
torsion \((i,j,k,l)\). With
\(\mathbf n_{ijk}
=
\mathbf r_{ji}\times\mathbf r_{jk},\) and \(\mathbf n_{jkl}
=
\mathbf r_{kj}\times\mathbf r_{kl},\)
we encode its reflection-safe geometry by
\begin{equation}
c_\phi
=
\widehat{\mathbf n}_{ijk}^{\top}
\widehat{\mathbf n}_{jkl},
\qquad
s_\phi
=
\big|
\widehat{\mathbf r}_{jk}^{\top}
\big(
\widehat{\mathbf n}_{ijk}
\times
\widehat{\mathbf n}_{jkl}
\big)
\big|.
\label{eq:proper_torsion}
\end{equation}
Hence, \(c_\phi=\cos\phi_{ijkl}\) and
\(s_\phi=|\sin\phi_{ijkl}|\), making the descriptor invariant to
reflection and path reversal.

The same lower-adjacency family
\(\operatorname{adj}_{2,2,1}\) can also induce an improper
configuration. For \(\sigma=(k,i,j)\) and \(\tau=(l,i,j)\), atom \(i\)
is the common center, \((i,j)\) is the out-of-plane bond, and
\((i,k,l)\) defines the reference plane. Let
\(\mathbf n_{ikl}=\mathbf r_{ik}\times\mathbf r_{il}\). We use
\begin{equation}
s_\alpha
=
\big|
\widehat{\mathbf r}_{ij}^{\top}
\widehat{\mathbf n}_{ikl}
\big|,
\qquad
c_\alpha
=
\sqrt{1-s_\alpha^2}.
\label{eq:improper_geometry}
\end{equation}
Proper and improper instances are distinguished by topological atom-role
resolution and processed by separate relation encoders, even though both
belong to \(\operatorname{adj}_{2,2,1}\).

\paragraph{Five-body relations.}
The relation \(\operatorname{adj}_{3,3,2}\) connects two rank-\(3\)
paths sharing a rank-\(2\) path. Let \(\nu=(j,k,l)\) be the shared path
and \(i,m\) the two nonshared atoms. The relative
attachment of \(i\) and \(m\) to the atoms of \(\nu\) induces two
five-body relation types. 

In the counter-oriented case,
\(\sigma=(i,j,k,l)\) and 
\(\tau=(j,k,l,m),\)
and the terminal planes are represented by
\[
\mathbf n_{\mathrm{ctr}}^{\sigma}
=
\mathbf r_{ij}\times\mathbf r_{ik},
\qquad
\mathbf n_{\mathrm{ctr}}^{\tau}
=
\mathbf r_{kl}\times\mathbf r_{km}.
\]
In the co-oriented case,
\(\sigma=(i,j,k,l)\) and \(\tau=(m,j,k,l),\) we compare the shared-path plane with the extension plane:
\[
\mathbf n_{\mathrm{co}}^{\mathrm{sh}}
=
\mathbf r_{jk}\times\mathbf r_{jl},
\qquad
\mathbf n_{\mathrm{co}}^{\mathrm{ext}}
=
\mathbf r_{ij}\times\mathbf r_{im}.
\]
The latter construction depends on all five atoms, unlike a comparison
between terminal faces that would omit the endpoint \(l\). For either
subtype \(\kappa\in\{\mathrm{ctr},\mathrm{co}\}\), the unoriented
inter-plane geometry is
\begin{equation}
c_\omega^\kappa
=
\big|
\widehat{\mathbf n}_1^{\kappa\top}
\widehat{\mathbf n}_2^\kappa
\big|,
\qquad
s_\omega^\kappa
=
\sqrt{1-(c_\omega^\kappa)^2
}.
\label{eq:five_body_geometry}
\end{equation}
The absolute inner product treats the planes as unoriented and preserves
reflection and path-reversal invariance. Counter- and co-oriented
instances correspond to distinct five-body topologies and therefore use
separate encoders.

\paragraph{Relation encoding.}
Each non-radial relation is represented by an invariant angular pair
\((c_\gamma,\widetilde s_\gamma)\), where
\(\gamma\in\{\theta,\phi,\alpha,\omega\}\). This pair defines a canonical
angle \(\bar\gamma\) such that
\((c_\gamma,\widetilde s_\gamma)
=
(\cos\bar\gamma,\sin\bar\gamma)\).
For bond angles and proper torsions,
\(\bar\theta,\bar\phi\in[0,\pi]\), whereas the unsigned improper and
five-body constructions yield
\(\bar\alpha,\bar\omega\in[0,\pi/2]\). Using only this first-order pair may
limit the representation of higher-frequency angular dependencies, so we
expand it with an order-\(K\) circular Chebyshev basis:
\begin{equation}
\operatorname{CircCheb}_{K}
(c_\gamma,\widetilde s_\gamma)
=
\left[
\{T_n(c_\gamma)\}_{n=1}^{K}
\;\middle\|\;
\{\widetilde s_\gamma U_{n-1}(c_\gamma)\}_{n=1}^{K}
\right],
\label{eq:circular_chebyshev}
\end{equation}
which yields the harmonics
\(\cos(n\bar\gamma)\) and \(\sin(n\bar\gamma)\) of the corresponding
canonical unoriented angle \(\bar\gamma\).
For relation \(\rho\) between paths \(\sigma\) and \(\tau\), we encode
its invariant geometry as
\begin{equation}
\mathbf g_{\sigma,\tau}^{\rho}
=
\begin{cases}
f_{\mathrm{cut}}(d_{ij})\operatorname{RBF}(d_{ij}),
& \rho=\operatorname{adj}_{0,0,1},\\[2pt]
\operatorname{CircCheb}_{K_\rho}
\bigl(c_\gamma,\widetilde s_\gamma\bigr),
& \text{otherwise},
\end{cases}
\label{eq:relation_geometry_encoding}
\end{equation}
where \(f_{\mathrm{cut}}\) is a smooth envelope vanishing at
\(r_{\mathrm{cut}}\); the second case covers all higher-order relations. The initial relation state is
\(\mathbf e_{\sigma,\tau}^{(0,\rho)}
=f_\rho^\kappa(\mathbf g_{\sigma,\tau}^{\rho})\in\mathbb R^{d_e}\), where \(f_\rho^\kappa\) encodes relation \(\rho\) with
resolved subtype \(\kappa\).

\subsection{Relation-Aware Path Message Passing}
\label{sec:message_passing}

Let \(\mathfrak R\) denote the full set of message-passing relations,
comprising the typed same-rank relations introduced in
Section~\ref{sec:typed_relations} and the cross-rank boundary and coboundary
relations. Each
\(\rho\in\mathfrak R\) defines a sender set
\(\mathcal S_\rho(\sigma)\) for a receiver path \(\sigma\), derived from
its boundary, coboundary, lower-adjacency, or upper-adjacency
neighborhood. At layer \(\ell\), \method maintains an invariant state
\(\mathbf h_\sigma^{(\ell)}
\in\mathbb R^{d_{\operatorname{rk}(\sigma)}}\) for every path
\(\sigma\in\mathcal P\), together with coordinates
\(\mathbf r_i^{(\ell)}\in\mathbb R^3\) for rank-\(0\) paths when
equivariant position updates are enabled.

The key distinction from conventional geometric message passing is that
each relation type jointly specifies the interaction topology, atom
roles, geometric context, and message function. For a same-rank relation
\(\rho\) and sender
\(\tau\in\mathcal S_\rho(\sigma)\), its current relation state is first
projected by:
$\widetilde{\mathbf e}_{\sigma,\tau}^{(\ell,\rho)}
=
\chi_\rho^{(\ell)}
\big(
\mathbf e_{\sigma,\tau}^{(\ell,\rho)}
\big)\in \mathbb R^{d_e},$
where \(\chi_\rho^{(\ell)}\) is relation- and layer-specific. The
corresponding message is
\begin{equation}
\mathbf m_{\sigma,\tau}^{(\ell,\rho)}
=
\psi_\rho^{(\ell)}
\big(
\mathbf h_\sigma^{(\ell)},
\mathbf h_\tau^{(\ell)},
\widetilde{\mathbf e}_{\sigma,\tau}^{(\ell,\rho)}
\big)
\in
\mathbb R^{d_{\operatorname{rk}(\sigma)}}.
\label{eq:path_message}
\end{equation}
For same-rank relations induced by
\(\mathcal N_{\downarrow}\) or \(\mathcal N_{\uparrow}\),
\(\mathbf e_{\sigma,\tau}^{(\ell,\rho)}\) carries the
force-field-aligned invariant geometry defined in
Section~\ref{sec:typed_relations}. Cross-rank incidence relations induced by
\(\mathcal B\) or \(\mathcal C\) propagate information directly between
contained and containing paths and therefore use
\begin{equation}
\mathbf m_{\sigma,\tau}^{(\ell,\rho)}
=
\psi_\rho^{(\ell)}
\big(
\mathbf h_\sigma^{(\ell)},
\mathbf h_\tau^{(\ell)}
\big).
\label{eq:incidence_message}
\end{equation}

Messages are aggregated independently by relation type and combined
through a rank-specific update:
\begin{equation}
\mathbf h_\sigma^{(\ell+1)}
=
\beta_{\operatorname{rk}(\sigma)}^{(\ell)}
\big(
\mathbf h_\sigma^{(\ell)},
\bigoplus_{\rho\in\mathfrak R}
\sum_{\tau\in\mathcal S_\rho(\sigma)}
\mathbf m_{\sigma,\tau}^{(\ell,\rho)}
\big),
\label{eq:path_update}
\end{equation}
where \(\bigoplus\) denotes concatenation in a fixed relation order, and
\(\beta_k^{(\ell)}\) is shared by all rank-\(k\) paths. This construction
preserves the semantic separation of pairwise, angular, torsion, and
higher-order interactions while allowing information to propagate across
the complete path hierarchy. Because all path states and relation
features entering Equations~\eqref{eq:path_message}, \eqref{eq:incidence_message}, and~\eqref{eq:path_update}
are invariant, every updated
\(\mathbf h_\sigma^{(\ell+1)}\) remains
\(\mathrm{E}(3)\)-invariant.

\noindent\textbf{Relation-state refinement.}
For each non-final layer, \method may update a same-rank relation state
using its projected representation:
\begin{equation}
a_{\sigma,\tau}^{(\ell,\rho)}
=
f_{e,\rho}^{(\ell)}
\big(
\widetilde{\mathbf e}_{\sigma,\tau}^{(\ell,\rho)}
\big),
\mathbf e_{\sigma,\tau}^{(\ell+1,\rho)}
=
\mathbf e_{\sigma,\tau}^{(\ell,\rho)}
+
a_{\sigma,\tau}^{(\ell,\rho)}
\widetilde{\mathbf e}_{\sigma,\tau}^{(\ell,\rho)}.
\label{eq:relation_refinement}
\end{equation}
Here, \(f_{e,\rho}^{(\ell)}\) produces an invariant sigmoid gate, allowing each relation state to evolve across layers
while preserving its topological role. For force field learning, coordinates remain fixed, so geometric descriptors are computed once, and only their latent relation states
are refined. For equivariant position prediction, geometric relation features are instead recomputed from \(\mathbf R^{(\ell+1)}\) before the next layer.

\paragraph{Equivariant coordinate update.}
When predicting future molecular configurations, only rank-\(0\)
coordinates are updated. For atom \(i\), the geometric increment is
computed from its pairwise
\(\operatorname{adj}_{0,0,1}\) messages:
\begin{equation}
\Delta\mathbf r_{i,\mathrm{geo}}^{(\ell)}
=
C
\sum_{j\in {S_{\mathrm{atom}}(i)}}
\big(
\mathbf r_i^{(\ell)}-\mathbf r_j^{(\ell)}
\big)
\xi^{(\ell)}
\big(
\mathbf m_{i,j}^{(\ell,\mathrm{atom})}
\big),
\label{eq:geometric_increment}
\end{equation}
where \(C\) is a fixed scalar,
\(\mathcal S_{\mathrm{atom}}(i)\) is the sender set induced by
\(\operatorname{adj}_{0,0,1}\), and \(\xi^{(\ell)}\) outputs an invariant
scalar. Without input velocities, the coordinates are updated as
\begin{equation}
\mathbf r_i^{(\ell+1)}
=
\mathbf r_i^{(\ell)}
+
\Delta\mathbf r_{i,\mathrm{geo}}^{(\ell)}.
\label{eq:coordinate_update_without_velocity}
\end{equation}
When velocities are available, following
ETNN~\cite{battiloro2025etnn}, we instead use
\begin{equation}
\begin{aligned}
\mathbf v_i^{(\ell+1)}
&=
\phi_v^{(\ell)}
\left(
\mathbf h_i^{(\ell)}
\right)
\mathbf v_i
+
\Delta\mathbf r_{i,\mathrm{geo}}^{(\ell)},
\\
\mathbf r_i^{(\ell+1)}
&=
\mathbf r_i^{(\ell)}
+
\mathbf v_i^{(\ell+1)},
\label{eq:velocity_coordinate_update}
\end{aligned}
\end{equation}
where \(\phi_v^{(\ell)}\) is an invariant scalar gate and \(\mathbf v_i\) is the fixed input velocity. In both variants, 
the coordinate update is
\(\mathrm{E}(3)\)-equivariant. When the initial velocity is zero, \(\mathbf v_i=\mathbf 0\),
Equations~\eqref{eq:velocity_coordinate_update}
and~\eqref{eq:coordinate_update_without_velocity} reduce to the same
coordinate update.

\subsection{Invariant and Equivariant Task Modes}
\label{sec:task_modes}

The same relation-aware path complex backbone supports both invariant
force field learning and equivariant future position prediction. 

\paragraph{Energy and conservative forces.}
For force field learning, the coordinates remain fixed and each layer
contributes to a rank-wise scalar readout:
\begin{equation}
\widehat E_\theta
=
\sum_{r=0}^{3}\widehat E^{(r)},
\qquad
\widehat E^{(r)}
=
\sum_{\sigma\in\mathcal P_r}
\sum_{\ell=1}^{L}
\rho_r^{(\ell)}
\big(
\mathbf h_\sigma^{(\ell)}
\big),
\label{eq:energy_readout}
\end{equation}
where \(\rho_r^{(\ell)}\) is a rank- and layer-specific scalar function.
The readout aggregates information from atom, pair, angle, and torsion
paths, whose representations have been enriched by typed pairwise,
angular, proper- and improper-torsion, five-body, and cross-rank
interactions. Atomic forces are obtained exclusively from the negative
energy gradient,
$\widehat{\mathbf F}_i
=
-\nabla_{\mathbf r_i}\widehat E_\theta,$
thereby yielding a conservative and \(\mathrm{E}(3)\)-equivariant force
field.

\begin{table*}[!ht]
\centering
\fontsize{9}{10}\selectfont
\setlength{\tabcolsep}{1.5pt} 
\begin{tabular}{lccccccccc}
\toprule
{Molecule}
&
{Target}
&
NequIP
&
SpookyNet
&
GemNetQ
&
DimeNet
&
PaiNN
&
NewtonNet
&
SO3KRATES
&
\method
\\
\midrule
\multirow{2}{*}{Aspirin}
& E & \textbf{0.13} & 0.151 & --    & 0.204 & 0.159 & 0.168 & 0.139 & \underline{0.137$\pm$0.010} \\
& F & \textbf{0.19} & 0.258 & 0.217 & 0.499 & 0.371 & 0.348 & 0.236 & \underline{0.211$\pm$0.001} \\
\midrule

\multirow{2}{*}{Ethanol}
& E & \textbf{0.05} & \underline{0.052} & --    & 0.064 & 0.063 & 0.061 & \underline{0.052} & \underline{0.052$\pm$0.001} \\
& F & 0.09 & 0.094 & \underline{0.088} & 0.230 & 0.230 & 0.211 & 0.096 & \textbf{0.075$\pm$0.001} \\
\midrule

\multirow{2}{*}{Malondialdehyde}
& E & 0.08 & 0.079 & --    & 0.104 & 0.091 & 0.096 & \underline{0.077} & \textbf{0.075$\pm$0.010} \\
& F & \underline{0.13} & 0.167 & 0.159 & 0.383 & 0.319 & 0.323 & 0.147 & \textbf{0.125$\pm$0.009} \\
\midrule

\multirow{2}{*}{Naphthalene}
& E & \underline{0.11} & 0.116 & --    & 0.122 & 0.117 & 0.118 & 0.115 & \textbf{0.087$\pm$0.003} \\
& F & \textbf{0.04} & 0.089 & \underline{0.051} & 0.215 & 0.083 & 0.084 & 0.074 & \underline{0.051$\pm$0.001} \\
\midrule

\multirow{2}{*}{Salicylic acid}
& E & 0.11 & 0.114 & --    & 0.134 & 0.114 & 0.115 & \underline{0.106} & \textbf{0.097$\pm$0.004} \\
& F & \textbf{0.09} & 0.180 & 0.124 & 0.374 & 0.209 & 0.197 & 0.145 & \underline{0.116$\pm$0.011} \\
\midrule

\multirow{2}{*}{Toluene}
& E & \underline{0.09} & 0.094 & --    & 0.102 & 0.097 & 0.094 & 0.095 & \textbf{0.076$\pm$0.001} \\
& F & \textbf{0.05} & 0.087 & 0.060 & 0.216 & 0.102 & 0.088 & 0.073 & \underline{0.055$\pm$0.002} \\
\midrule

\multirow{2}{*}{Uracil}
& E & \underline{0.10} & 0.105 & --    & 0.115 & 0.104 & 0.107 & 0.103 & \textbf{0.097$\pm$0.001} \\
& F & \textbf{0.08} & 0.119 & 0.104 & 0.301 & 0.140 & 0.149 & 0.111 & \underline{0.088$\pm$0.004} \\
\bottomrule
\end{tabular}
\caption{MAEs for energy ($\mathrm{kcal\,mol^{-1}}$) and forces ($\mathrm{kcal\,mol^{-1}}\,\text{\AA}^{-1}$) on MD17 with 1K training samples. The best and the second-best results are {bolded} and {underlined}, respectively. }
\label{tab:md17_force_field}
\end{table*}

\paragraph{Equivariant future position prediction.}
For molecular future position prediction, no additional coordinate
decoder is required. Given
\((\mathbf Z,\mathbf R,\mathbf V,\mathcal E_{\mathrm{bond}})\), the
equivariant update in Section~\ref{sec:message_passing} evolves the atomic
coordinates across \(L\) layers, and the model directly returns
$\widehat{\mathbf R}
=
\mathbf R^{(L)}.$
The model is trained against the target future coordinates using the
corresponding coordinate loss. Thus, \method uses one higher-order
backbone for both invariant scalar prediction with conservative forces
and direct equivariant geometric prediction.

\section{Theoretical Analysis}
\label{sec:theoretical_analysis}

We establish that \method respects atom relabeling, Euclidean symmetry,
and the arbitrary stored orientation of each path. Specifically, path and
relation features transform as permutation-indexed invariant scalars, while atomic coordinates and layer-generated velocities are permutation- and \(\mathrm{E}(3)\)-equivariant. All detailed proofs are provided in
Appendix~A.


For an atom permutation \(\pi\in S_N\), let
\(\pi_\#(i_0,\ldots,i_r)
=
\bigl(\pi(i_0),\ldots,\pi(i_r)\bigr)\)
denote the induced relabeling of a path. For
\(g=(Q,\mathbf a)\in\mathrm{E}(3)\), where
\(Q\in\mathrm{O}(3)\), define the jointly transformed molecular
configuration by
\(z'_{\pi(i)}=z_i\),
\(\mathbf r'_{\pi(i)}=Q\mathbf r_i+\mathbf a\), and,
when velocities are available,
\(\mathbf v'_{\pi(i)}=Q\mathbf v_i\).

\begin{proposition}
\label{prop:path_initialization}
For every path \(\sigma\in\mathcal P\), the rank-wise initializer satisfies $\Phi_{\operatorname{rk}(\sigma)}
\left(
\pi_\#(\sigma);
\mathbf Z',\mathbf R'
\right)
=
\Phi_{\operatorname{rk}(\sigma)}
\left(
\sigma;
\mathbf Z,\mathbf R
\right).$
Moreover, letting \(\operatorname{rev}(\sigma)\) denote path reversal,
$\Phi_{\operatorname{rk}(\sigma)}
\left(
\operatorname{rev}(\sigma);
\mathbf Z,\mathbf R
\right)
=
\Phi_{\operatorname{rk}(\sigma)}
\left(
\sigma;
\mathbf Z,\mathbf R
\right).$
Hence, the initial path states are permuted consistently under atom
relabeling, remain invariant under \(\mathrm{E}(3)\), and are independent
of the stored path orientation.
\end{proposition}

\begin{proposition}
\label{prop:relation_geometry}
Let \(\rho\in\mathfrak R_{\mathrm{same}}\) be a typed same-rank relation
between paths \(\sigma\) and \(\tau\), with invariant descriptor
\(\mathbf g_{\sigma,\tau}^{\rho}\) defined in
Equation~\eqref{eq:relation_geometry_encoding}. Then
$\mathbf g_{\pi_\#(\sigma),\pi_\#(\tau)}^{\rho}
\left(
\mathbf Z',\mathbf R'
\right)
=
\mathbf g_{\sigma,\tau}^{\rho}
\left(
\mathbf Z,\mathbf R
\right).$
The
descriptor is also independent of the stored orientation of either path:
$\mathbf g_{\operatorname{rev}(\sigma),\tau}^{\rho}
=
\mathbf g_{\sigma,\tau}^{\rho}
=
\mathbf g_{\sigma,\operatorname{rev}(\tau)}^{\rho}.$
Consequently, the indexed collection of relation states is
permutation-equivariant, while each relation feature is
\(\mathrm{E}(3)\)- and path-reversal-invariant.
\end{proposition}


Let the scalar path states, same-rank relation states, and atomic
coordinates at layer \(\ell\) be
\(\mathbf H^{(\ell)}
=
\{\mathbf h_\sigma^{(\ell)}\}_{\sigma\in\mathcal P}\),
\(\mathbf E^{(\ell)}
=
\{\mathbf e_{\sigma,\tau}^{(\ell,\rho)}\}_{
\substack{
\rho\in\mathfrak R_{\mathrm{same}},\,
\sigma\in\mathcal P,\\
\tau\in\mathcal S_\rho(\sigma)
}}\), and
\(\mathbf R^{(\ell)}
=
\{\mathbf r_i^{(\ell)}\}_{i\in\mathcal P_0}\).
When velocities are available,
\(\mathbf V=\{\mathbf v_i\}_{i\in\mathcal P_0}\)
denotes the supplied input velocity field, while
\(\mathbf V^{(\ell+1)}
=
\{\mathbf v_i^{(\ell+1)}\}_{i\in\mathcal P_0}\)
denotes the velocity field generated by layer \(\ell\).



\begin{theorem}
\label{thm:epic_equivariance}
An \method layer, written as
\begin{equation}
\begin{aligned}
\bigl(
\mathbf H^{(\ell+1)},
\mathbf E^{(\ell+1)},
&~\mathbf R^{(\ell+1)},
\mathbf V^{(\ell+1)}
\bigr)
=\\
&\operatorname{EPiC}^{(\ell)}
\bigl(
\mathbf H^{(\ell)},
\mathbf E^{(\ell)},
\mathbf R^{(\ell)},
\mathbf V
\bigr),
\end{aligned}
\label{eq:epic_layer}
\end{equation}
is equivariant to atom permutations and \(\mathrm{E}(3)\)
transformations: path and relation states are permuted consistently with
their underlying paths while remaining \(\mathrm{E}(3)\)-invariant, and
atomic coordinates and layer-generated velocities are permutation- and
\(\mathrm{E}(3)\)-equivariant. Velocity quantities are omitted when unavailable. Moreover, reversing the stored orientation
of any path leaves all invariant states and model outputs unchanged.
\end{theorem}

\begin{table*}[!ht]
\centering
\fontsize{9}{10}\selectfont
\setlength{\tabcolsep}{1.2pt} 
\begin{tabular}{lccccccc}
\toprule
Model
& Aspirin
& Ethanol
& Malondialdehyde
& Naphthalene
& Salicylic
& Toluene
& Uracil \\
\midrule



GMN
& $10.14{\pm}0.03$
& $4.83{\pm}0.01$
& $13.11{\pm}0.03$
& $0.40{\pm}0.01$
& $0.91{\pm}0.01$
& $\mathbf{10.22{\pm}0.08}$
& $0.59{\pm}0.01$ \\

TFN ($l_{\max}{=}2$)
& $12.37{\pm}0.18$
& $4.81{\pm}0.04$
& $13.62{\pm}0.08$
& $0.49{\pm}0.01$
& $1.03{\pm}0.02$
& $10.89{\pm}0.01$
& $0.84{\pm}0.02$ \\

SE(3)-Tr. ($l_{\max}{=}2$)
& $11.12{\pm}0.06$
& $\underline{4.74{\pm}0.13}$
& $13.89{\pm}0.02$
& $0.52{\pm}0.01$
& $1.13{\pm}0.02$
& $10.88{\pm}0.06$
& $0.79{\pm}0.02$ \\

HEGNN (best)
& $\underline{9.94{\pm}0.07}$
& $\mathbf{4.62{\pm}0.01}$
& $\underline{12.85{\pm}0.01}$
& $\mathbf{0.37{\pm}0.01}$
& $\underline{0.88{\pm}0.02}$
& $\underline{10.55{\pm}0.16}$
& $\mathbf{0.52{\pm}0.01}$ \\

\method
& $\mathbf{9.64{\pm}0.16}$
& $\mathbf{4.62{\pm}0.00}$
& $\mathbf{12.81{\pm}0.01}$
& $\underline{0.38{\pm}0.01}$
& $\mathbf{0.84{\pm}0.02}$
& $10.82{\pm}0.07$
& $\underline{0.53{\pm}0.01}$ \\
\bottomrule
\end{tabular}
\caption{MSE ($\times 10^{-2}$) on MD17. Lower values indicate better performance. HEGNN (best) reports the best result for each molecule over $l_{\max}\in\{1,2,3,6\}$. The best and the second-best results are {bolded} and {underlined}, respectively.
}
\label{tab:md17_trajectory}
\end{table*}

\section{Experiments}
\label{sec:experiments}

We evaluate \method across diverse molecular systems and prediction tasks. For force field
learning, we benchmark on MD17~\cite{Chmiela2017} and
rMD17~\cite{Christensen2020}, then assess generalization to more diverse
chemical spaces using RNA-Diverse~\cite{Takaba2024},
Non-Capped-Peptides, and Radical-Dipeptides~\cite{seute2024grappa},
where higher-order interactions may be more important. For future position
prediction, we follow the HEGNN protocol on MD17~\cite{cen2024hegnn}.
Complete results and additional datasets, baselines, and implementation details are
provided in Appendices~D and~C.

\paragraph{Results on MD17 and rMD17.}
As shown in Table~\ref{tab:md17_force_field}, \method ranks first on
\(7\) of the \(14\) MD17 molecule--target combinations and second on the
remaining \(7\). It achieves the lowest energy MAE on five molecules and
the lowest force MAE on Ethanol and Malondialdehyde. Averaged across the
seven molecules, \method obtains energy and force MAEs of \(0.089\) and
\(0.103\), respectively, yielding the best average energy accuracy while
remaining close to NequIP's average force MAE of \(0.096\).
We further evaluate \method on rMD17,
where it obtains average energy and force MAEs of \(0.0261\) and \(0.0979\)
and remains competitive on several molecules, although specialized \(\mathrm{SO}(3)\)-equivariant potentials remain stronger. 
Full rMD17 results are provided in
Appendix~D.

\paragraph{Results on complex molecular systems.}
As shown in Table~\ref{tab:complex_force_field_results}, \method achieves the lowest energy and force errors on all three datasets. On RNA-Diverse, it reduces the energy error from \(3.3\) to \(1.1\) and the force error from \(3.7\) to \(0.5\) relative to Grappa. Similar improvements are observed on Non-Capped-Peptides, where \method obtains energy and force errors of \(2.1\) and \(0.8\), compared with \(2.2\) and \(6.1\) for Grappa. On Radical-Dipeptides, \method lowers the errors from \(3.3\) to \(1.9\) for energy and from \(6.8\) to \(1.2\) for forces.

\begin{table}[!ht]
\centering
\fontsize{9}{10}\selectfont
\setlength{\tabcolsep}{1.09pt} 
\begin{tabular}{lcccccc}
\toprule
Dataset
& Metric
& \method
& Grappa
& Espaloma
& \makecell{GAFF-\\2.11}
& \makecell{ff14SB\\RNA.OL3} \\
\midrule
\multirow{2}{*}{\makecell{Radical-\\Dipeptides}}
& E
& $\mathbf{1.9} \pm \mathbf{0.1}$
& \underline{3.3}
& --
& --
& -- \\
& F
& $\mathbf{1.2} \pm \mathbf{0.0}$
& \underline{6.8}
& --
& --
& -- \\
\midrule
\multirow{2}{*}{\makecell{Non-Capped-\\Peptides}}
& E
& $\mathbf{2.1} \pm \mathbf{0.1}$
& \underline{2.2}
& --
& 4.2
& -- \\
& F
& $\mathbf{0.8} \pm \mathbf{0.1}$
& \underline{6.1}
& --
& 12.1
& -- \\
\midrule
\multirow{2}{*}{RNA-Diverse}
& E
& $\mathbf{1.1} \pm \mathbf{0.0}$
& \underline{3.3}
& 4.2
& 6.5
& 6.0 \\
& F
& $\mathbf{0.5} \pm \mathbf{0.1}$
& \underline{3.7}
& 4.4
& 16.7
& 19.4 \\
\bottomrule
\end{tabular}
\caption{
RMSE for energy ($\mathrm{kcal\,mol^{-1}}$) and forces ($\mathrm{kcal\,mol^{-1}}\,\text{\AA}^{-1}$) on RNA-Diverse, Non-Capped-Peptides, and Radical-Dipeptides datasets. The best and the second-best results are {bolded} and {underlined}, respectively.}
\label{tab:complex_force_field_results}
\end{table}

\paragraph{Molecular future position prediction.}
As shown in Table~\ref{tab:md17_trajectory}, \method achieves the lowest prediction error on four of the seven molecules. In particular, it outperforms the best HEGNN configuration on Aspirin, Malondialdehyde, and Salicylic acid, while obtaining the second-best results on Naphthalene and Uracil. On Toluene, \method remains comparable to the strongest baselines but is outperformed by GMN and HEGNN.

\paragraph{Ablation study.}
Table~\ref{tab:relation_ablation} examines both geometric descriptors
and relation families. Angular geometry provides the largest improvement,
while torsional and five-body descriptors further reduce both errors.
Removing any relation family degrades performance, with angular and
cross-rank removal causing the largest force errors. These complementary
ablations support both the force-field-aligned geometry and the typed
path communication underlying \method.

\begin{table}[!ht]
\centering
\small
\setlength{\tabcolsep}{4pt}
\begin{tabular}{lcc}
\toprule
Relation configuration & Energy MAE $\downarrow$ & Force MAE $\downarrow$ \\
\midrule
\multicolumn{3}{l}{\textit{Geometry ablation}} \\
Generic ETNN relations          & 0.1430 & 0.2551 \\
No geometric relation features  & 0.2978 & 0.4880 \\
\quad + Pairwise                & 0.3015 & 0.4448 \\
\quad + Angular                 & 0.0895 & 0.2225 \\
\quad + Proper/improper torsion & 0.0823 & 0.2168 \\
\midrule
\multicolumn{3}{l}{\textit{Relation-family ablation}} \\
\quad $-$ Pairwise                & 0.0852 & 0.2277 \\
\quad $-$ Angular                 & 0.1739 & 0.3159 \\
\quad $-$ Proper/improper torsion & 0.1080 & 0.2301 \\
\quad $-$ Five-body               & 0.0894 & 0.2393 \\
\quad $-$ Cross-rank              & 0.1121 & 0.2872 \\
\midrule
Full \method & \textbf{0.0718} & \textbf{0.2075} \\
\bottomrule
\end{tabular}
\caption{Geometry and relation-family ablations on rMD17 Aspirin.
$+$ adds geometry with fixed connectivity; $-$ removes
the corresponding family's connections, encoders, and
messages. Full \method includes all families and descriptors.}
\label{tab:relation_ablation}
\end{table}

\section{Conclusion}
\label{sec:conclusion}
We introduced \method, a force-field-aligned
\(\mathrm{E}(3)\)-equivariant path complex architecture that represents
molecular many-body structure through ranked paths and typed relations.
Unlike atom-centered models, \method unifies pairwise,
angular, proper- and improper-torsion, selected five-body, and
cross-rank interactions within one message-passing domain, supporting
invariant energy prediction with conservative forces and direct
equivariant future position prediction. Experiments on MD17, rMD17, chemically diverse benchmarks, and future position prediction demonstrate the effectiveness of
explicitly organizing interaction order, atom roles, and geometric context within a single higher-order representation.

\section*{Acknowledgments}
This study was supported in part by the Endeavour Fund -- Smart Ideas initiative from the New Zealand Ministry of Business, Innovation and Employment (MBIE) under contract RTVU2301, the Royal Society of New Zealand through the Catalyst: Seeding Grant (CSG-VUW2503), and the Explorer Grant 25/910/A from the Health Research Council of New Zealand.

\appendix


\section{Theoretical Analysis}
\label{app:theoretical_analysis_proof}
\subsection{Proof of Proposition~1}
\label{app:proof_path_initialization}

\begin{proof}
Let \(g=(Q,\mathbf a)\in \mathrm{E}(3)\), with \(Q\in \mathrm{O}(3)\). Under the joint atom
relabeling and Euclidean transformation,
\[
z'_{\pi(i)}=z_i,
\qquad
\mathbf r'_{\pi(i)}=Q\mathbf r_i+\mathbf a.
\]
Hence, every relative displacement satisfies
\begin{equation}
\mathbf r'_{\pi(i)\pi(j)}
=
\mathbf r'_{\pi(j)}-\mathbf r'_{\pi(i)}
=
Q\mathbf r_{ij}.
\label{eq:init_relative_transform}
\end{equation}
Because \(Q^\top Q=I\), distances and inner products are preserved:
\[
\|\mathbf r'_{\pi(i)\pi(j)}\|_2
=
\|\mathbf r_{ij}\|_2,
\qquad
(Q\mathbf u)^\top(Q\mathbf v)
=
\mathbf u^\top\mathbf v.
\]
Cross products transform as
\[
(Q\mathbf u)\times(Q\mathbf v)
=
\det(Q)\,Q(\mathbf u\times\mathbf v),
\]
so their norms and absolute scalar triple products are also preserved.

For rank \(0\), the feature depends only on the atomic type:
\[
\Phi_0(z'_{\pi(i)})
=
f_0(A(z_i))
=
\Phi_0(z_i).
\]

For rank \(1\), the initializer depends only on
\(f_{\mathrm{cut}}(d_{ij})\operatorname{RBF}(d_{ij})\). Since
\[
d'_{\pi(i)\pi(j)}
=
\|Q\mathbf r_{ij}\|_2
=
d_{ij},
\]
the rank-\(1\) feature is unchanged by both the Euclidean transformation and
atom relabeling. Path reversal exchanges \(i\) and \(j\), but
\(d_{ji}=d_{ij}\), so
\[
\Phi_1(j,i)=\Phi_1(i,j).
\]

For rank \(2\), consider \(\sigma=(i,j,k)\). Its initializer is constructed
from
\[
d_{ij}+d_{jk},\quad
|d_{ij}-d_{jk}|,\quad
d_{ij}d_{jk},\quad
d_{ik},
\]
together with centroid distances, the angle cosine \(c_\theta\), its square,
and the triangle area \(A_{ijk}\). Distances, centroid distances, and
\(c_\theta\) are preserved by \(\mathrm{E}(3)\), while
\[
A_{ijk}
=
\frac12
\left\|
\mathbf r_{ij}\times\mathbf r_{ik}
\right\|_2
\]
is also invariant because orthogonal transformations preserve the norm of
the cross product. Under path reversal,
\[
(i,j,k)\mapsto(k,j,i),
\]
the consecutive distances \(d_{ij}\) and \(d_{jk}\) are exchanged, while
\(d_{ik}\), \(c_\theta\), \(A_{ijk}\), and the central-atom
centroid distance remain unchanged. The endpoint-centroid distances are
also exchanged, but they enter only through their mean and absolute
difference. Therefore,
\[
\Phi_2(k,j,i)=\Phi_2(i,j,k).
\]

For rank \(3\), consider \(\sigma=(i,j,k,l)\) and define
\[
\mathbf b_1=\mathbf r_{ij},
\qquad
\mathbf b_2=\mathbf r_{jk},
\qquad
\mathbf b_3=\mathbf r_{kl}.
\]
All distance terms, angle cosines, triangle areas, diagonal-based areas, and
the absolute tetrahedral volume are \(\mathrm{E}(3)\)-invariant by the preceding
identities. The torsional descriptor is also invariant: its plane normals
transform as axial vectors, so their inner product is preserved, while the
absolute scalar triple-product term removes the sign introduced by a
reflection.

Under path reversal,
\[
(i,j,k,l)\mapsto(l,k,j,i),
\]
the outer bond lengths \(d_{ij}\) and \(d_{kl}\) are exchanged, as are the
skip distances \(d_{ik}\) and \(d_{jl}\), the terminal angle descriptors
\(c_{\theta_{ijk}}\) and \(c_{\theta_{jkl}}\), and the face areas
\(A_{ijk}\) and \(A_{jkl}\). Each exchanged pair enters only through a
sum, absolute difference, or product and is therefore unchanged. Moreover,
\[
\mathbf b_1'=-\mathbf b_3,
\qquad
\mathbf b_2'=-\mathbf b_2,
\qquad
\mathbf b_3'=-\mathbf b_1.
\]
If
\[
\mathbf n_1=\mathbf b_1\times\mathbf b_2,
\qquad
\mathbf n_2=\mathbf b_2\times\mathbf b_3,
\]
then
\[
\mathbf n_1'=-\mathbf n_2,
\qquad
\mathbf n_2'=-\mathbf n_1.
\]
Consequently,
\[
\widehat{\mathbf n}_1'{}^\top
\widehat{\mathbf n}_2'
=
\widehat{\mathbf n}_1^\top
\widehat{\mathbf n}_2,
\]
and the unsigned sine component of the torsion is also unchanged. The
absolute tetrahedral volume and diagonal-induced area are invariant under
reversal as well. Hence,
\[
\Phi_3(l,k,j,i)=\Phi_3(i,j,k,l).
\]

Therefore, for every rank \(r\in\{0,1,2,3\}\), the initializer assigns the
same feature to corresponding paths after atom relabeling and any
\(\mathrm{E}(3)\) transformation, while reversing the stored orientation of a path
does not change its feature. 
\end{proof}

\subsection{Proof of Proposition~2}
\label{app:proof_relation_geometry}

\begin{proof}
Let \((Q,\mathbf a)\in \mathrm{E}(3)\), where \(Q\in \mathrm{O}(3)\). Under the joint atom
relabeling and Euclidean transformation,
\[
\mathbf r'_{\pi(i)}
=
Q\mathbf r_i+\mathbf a.
\]
Hence, every relative displacement transforms as
\begin{equation}
\mathbf r'_{\pi(i)\pi(j)}
=
\mathbf r'_{\pi(j)}-\mathbf r'_{\pi(i)}
=
Q\mathbf r_{ij}.
\label{eq:relation_relative_transform}
\end{equation}
Since \(Q^\top Q=I\), orthogonal transformations preserve norms and inner
products:
\begin{equation}
\|Q\mathbf u\|_2=\|\mathbf u\|_2,
\qquad
(Q\mathbf u)^\top(Q\mathbf v)
=
\mathbf u^\top\mathbf v.
\label{eq:relation_orthogonal_invariance}
\end{equation}
Cross products satisfy
\begin{equation}
(Q\mathbf u)\times(Q\mathbf v)
=
\det(Q)\,Q(\mathbf u\times\mathbf v),
\label{eq:relation_cross_transform}
\end{equation}
so plane normals acquire only the common reflection sign
\(\det(Q)\).

\paragraph{Pairwise relations.}
For
\(\rho=\operatorname{adj}_{0,0,1}\), the geometric input is
\(d_{ij}=\|\mathbf r_{ij}\|_2\). By
Equations~\eqref{eq:relation_relative_transform} and~\eqref{eq:relation_orthogonal_invariance},
\[
d'_{\pi(i)\pi(j)}
=
\|Q\mathbf r_{ij}\|_2
=
d_{ij}.
\]
Therefore,
\[
f_{\mathrm{cut}}(d'_{\pi(i)\pi(j)})\operatorname{RBF}
\left(
d'_{\pi(i)\pi(j)}
\right)
=
f_{\mathrm{cut}}(d_{ij})\operatorname{RBF}(d_{ij}).
\]
Exchanging the two atoms under path reversal also leaves the distance
unchanged because \(d_{ji}=d_{ij}\).


\paragraph{Three-body angular relations.}
For the shared-atom relation
\(\operatorname{adj}_{1,1,0}\), let the receiver and sender
rank-\(1\) paths share atom \(j\), with nonshared atoms \(i\)
and \(k\). After semantic role resolution, the descriptor is
constructed from
\[
c_\theta
=
\widehat{\mathbf r}_{ji}^{\top}
\widehat{\mathbf r}_{jk},
\qquad
\widetilde{s}_\theta
=
\sqrt{1-c_\theta^2}.
\]
Equation~\eqref{eq:relation_orthogonal_invariance} gives
\(c_\theta'=c_\theta\), and therefore
\(\widetilde{s}_\theta'=\widetilde{s}_\theta\).
Reversing either stored rank-\(1\) path does not change the
shared and nonshared atom roles. Exchanging the two rays only
reverses their order in the inner product and therefore also
leaves the descriptor unchanged.

For the coface-conditioned relation
\(\operatorname{adj}_{1,1,2}\) under triangle-complete
rank-\(2\) support, the receiver and sender are distinct members of
\(\mathcal F_1^\triangle(\upsilon)\), where
\(\upsilon=(i,j,k)\in\mathcal P_2\), as defined in Appendix~\ref{app:relation_inventory}. Every instance mediated
by \(\upsilon\) uses the coface-level descriptor
\[
c_{\theta(\upsilon)}
=
\widehat{\mathbf r}_{ji}^{\top}
\widehat{\mathbf r}_{jk},
\qquad
\widetilde{s}_{\theta(\upsilon)}
=
\sqrt{1-c_{\theta(\upsilon)}^2}.
\]
Its invariance follows from the same norm- and
inner-product-preservation argument, independently of which
two members of
\(\mathcal F_1^\triangle(\upsilon)\) form the receiver--sender
pair. Reversing the mediator maps
\((i,j,k)\) to \((k,j,i)\), under which
\(\theta_{kji}=\theta_{ijk}\). Reversing either participating
rank-\(1\) path also leaves its represented unordered pair
unchanged. Hence, the coface-level descriptor remains
\(\mathrm{E}(3)\)-invariant and path-reversal-consistent under
triangle-complete rank-\(2\) support.

\paragraph{Proper four-body relations.}
Using a canonical representative ordering, let the resolved chain be
\((i,j,k,l)\), and define
\[
\mathbf b_1=\mathbf r_{ij},
\qquad
\mathbf b_2=\mathbf r_{jk},
\qquad
\mathbf b_3=\mathbf r_{kl},
\]
with plane normals
\[
\mathbf n_1=\mathbf b_1\times\mathbf b_2,
\qquad
\mathbf n_2=\mathbf b_2\times\mathbf b_3.
\]
The proper-torsion descriptor is
\[
c_\phi
=
\widehat{\mathbf n}_1^\top\widehat{\mathbf n}_2,
\qquad
\widetilde s_\phi
=
\left|
\widehat{\mathbf b}_2^\top
\left(
\widehat{\mathbf n}_1\times\widehat{\mathbf n}_2
\right)
\right|.
\]
Under \((Q,\mathbf a)\), both normals transform as
\[
\mathbf n_q'
=
\det(Q)\,Q\mathbf n_q,
\qquad q\in\{1,2\}.
\]
Consequently,
\[
c_\phi'
=
\widehat{\mathbf n}_1'{}^\top\widehat{\mathbf n}_2'
=
\widehat{\mathbf n}_1^\top\widehat{\mathbf n}_2
=
c_\phi.
\]
Using Equation~\eqref{eq:relation_cross_transform},
\[
\widetilde s_\phi'
=
\left|
\det(Q)\,
\widehat{\mathbf b}_2^\top
\left(
\widehat{\mathbf n}_1\times\widehat{\mathbf n}_2
\right)
\right|
=
\widetilde s_\phi.
\]

Reversing either stored rank-\(2\) path leaves its central atom and endpoint
set unchanged, so semantic role resolution recovers the same four-atom
chain up to complete reversal. Under
\[
(i,j,k,l)\mapsto(l,k,j,i),
\]
the bond vectors satisfy
\[
\mathbf b_1'=-\mathbf b_3,
\qquad
\mathbf b_2'=-\mathbf b_2,
\qquad
\mathbf b_3'=-\mathbf b_1,
\]
and hence
\[
\mathbf n_1'=-\mathbf n_2,
\qquad
\mathbf n_2'=-\mathbf n_1.
\]
It follows directly that
\[
c_\phi'=c_\phi,
\qquad
\widetilde s_\phi'=\widetilde s_\phi.
\]
Thus all equivalent stored orientations of the two rank-\(2\) paths produce
the same proper-torsion descriptor.

\paragraph{Improper four-body relations.}
Let \(i\) be the resolved central atom, \(j\) the common neighbor, and
\(k,l\) the remaining neighbors. Define
\[
\mathbf n_{ikl}
=
\mathbf r_{ik}\times\mathbf r_{il},
\]
and
\[
\widetilde s_\alpha
=
\left|
\widehat{\mathbf r}_{ij}^{\top}
\widehat{\mathbf n}_{ikl}
\right|,
\qquad
c_\alpha
=
\sqrt{1-\widetilde s_\alpha^2}.
\]
Under an orthogonal transformation,
\[
\left|
\widehat{\mathbf r}_{ij}'{}^\top
\widehat{\mathbf n}_{ikl}'
\right|
=
\left|
\det(Q)\,
\widehat{\mathbf r}_{ij}^{\top}
\widehat{\mathbf n}_{ikl}
\right|
=
\widetilde s_\alpha.
\]
Therefore, both \(c_\alpha\) and \(\widetilde s_\alpha\) are
\(\mathrm{E}(3)\)-invariant. Reversing either participating path may exchange
\(k\) and \(l\), which negates the plane normal:
\[
\mathbf n_{ilk}
=
-\mathbf n_{ikl}.
\]
The absolute projection removes this sign, so the descriptor remains
unchanged.

\paragraph{Five-body relations.}
For either the counter-oriented or co-oriented relation, let
\(\mathbf n_1^\kappa\) and \(\mathbf n_2^\kappa\) denote the two resolved
plane normals, where
\(\kappa\in\{\mathrm{ctr},\mathrm{co}\}\). Their descriptor is
\[
c_\omega^\kappa
=
\left|
\widehat{\mathbf n}_1^{\kappa\top}
\widehat{\mathbf n}_2^\kappa
\right|,
\qquad
\widetilde s_\omega^\kappa
=
\sqrt{
1-(c_\omega^\kappa)^2
}.
\]
Both normals transform according to
Equation~\eqref{eq:relation_cross_transform}; therefore,
\[
\left|
\widehat{\mathbf n}_1^{\kappa\prime\top}
\widehat{\mathbf n}_2^{\kappa\prime}
\right|
=
\left|
\widehat{\mathbf n}_1^{\kappa\top}
\widehat{\mathbf n}_2^\kappa
\right|.
\]
Reversing either rank-\(3\) path preserves the nonshared atoms, attachment
atoms, and shared-path membership resolved by the relation construction.
It may reverse the ordering of one of the defining planes and hence negate
its normal, but
\[
\left|
(-\widehat{\mathbf n}_1^\kappa)^\top
\widehat{\mathbf n}_2^\kappa
\right|
=
\left|
\widehat{\mathbf n}_1^{\kappa\top}
\widehat{\mathbf n}_2^\kappa
\right|.
\]
Thus the five-body descriptor is independent of the stored orientations of
the participating paths.

\paragraph{Basis expansion and learned projection.}
The preceding arguments show that the scalar inputs
\[
d_{ij},
\qquad
(c_\gamma,\widetilde s_\gamma),
\quad
\gamma\in\{\theta,\phi,\alpha,\omega\},
\]
are unchanged under atom relabeling, \(\mathrm{E}(3)\) transformations, and path
reversal. Since \(f_{\mathrm{cut}}\), \(\operatorname{RBF}\), and
\(\operatorname{CircCheb}_{K_\rho}\) are deterministic functions of these
scalars, the encoded geometry satisfies
\[
\mathbf g_{\pi_\#(\sigma),\pi_\#(\tau)}^\rho
(\mathbf Z',\mathbf R')
=
\mathbf g_{\sigma,\tau}^\rho(\mathbf Z,\mathbf R),
\]
and
\[
\mathbf g_{\operatorname{rev}(\sigma),\tau}^\rho
=
\mathbf g_{\sigma,\tau}^\rho
=
\mathbf g_{\sigma,\operatorname{rev}(\tau)}^\rho.
\]
Finally, the resolved subtype \(\kappa\) is preserved under
atom relabeling and path reversal. Applying the shared
encoder \(f_\rho^\kappa\) to equal inputs gives the same
initial relation state.
\end{proof}

\subsection{Proof of Theorem~3}
\label{app:proof_epcnn_equivariance}

\paragraph{Velocity convention.}
The supplied velocity field \(\mathbf V\) is reused at every
layer, while \(\mathbf V^{(\ell+1)}\) is used in the corresponding
coordinate update. We therefore induct over path states, relation
states, and coordinates, and establish velocity equivariance directly.

\begin{proof}

Let \(\pi\in S_N\) be an atom permutation and let
\(g=(Q,\mathbf a)\in \mathrm{E}(3)\), where \(Q\in \mathrm{O}(3)\). We define their joint
action on atomic attributes, coordinates, and velocities by
\begin{equation}
z'_{\pi(i)}=z_i,
\qquad
\mathbf r_{\pi(i)}^{\prime(\ell)}
=
Q\mathbf r_i^{(\ell)}+\mathbf a,
\qquad
\mathbf v_{\pi(i)}^{\prime}
=
Q\mathbf v_i. 
\label{eq:joint_symmetry_action}
\end{equation}
We also relabel the covalent bond set as
\begin{equation}
\mathcal E_{\mathrm{bond}}'
=
\left\{
\{\pi(i),\pi(j)\}:
\{i,j\}\in\mathcal E_{\mathrm{bond}}
\right\}.
\label{eq:bond_relabeling}
\end{equation}
The permutation induces a relabeling of every path,
\begin{equation}
\pi_\#(i_0,\ldots,i_r)
=
\bigl(\pi(i_0),\ldots,\pi(i_r)\bigr).
\label{eq:induced_path_relabeling}
\end{equation}
Thus, the covalent topology is supplied as part of the input and
relabelled consistently under \(\pi\), rather than independently
reconstructed after transformation.
Canonical endpoint truncation is preserved under
\(\pi_\#\), and therefore
\[
\pi_\#
\bigl(
\mathcal B(\sigma)
\bigr)
=
\mathcal B
\bigl(
\pi_\#(\sigma)
\bigr),
\qquad
\pi_\#
\bigl(
\mathcal C(\sigma)
\bigr)
=
\mathcal C
\bigl(
\pi_\#(\sigma)
\bigr).
\]
Consequently, atom relabeling preserves canonical boundary,
coboundary, lower-adjacency, and upper-adjacency
neighborhoods.

It remains to consider the triangle-complete rank-\(2\)
support defined in
Appendix~\ref{app:relation_inventory}. For
\(\upsilon=(i,j,k)\), the endpoint pair belongs to
\(\mathcal A_1^\triangle(\upsilon)\) precisely when
\((i,k)\in\mathcal P_1\). Covalent-pair membership is
preserved by Equation~\eqref{eq:bond_relabeling}, while
cutoff-pair membership is preserved because
\(d'_{\pi(i)\pi(k)}
=
\left\|
Q(\mathbf r_k-\mathbf r_i)
\right\|_2
=
d_{ik}.\)
Since path membership and relation instances are constructed
from \(\mathbf R^{(0)}\) and retained throughout the
coordinate updates, this establishes preservation of the
triangle-complete support at every layer.
It follows that
\[
\pi_\#
\left(
\mathcal A_1^\triangle(\upsilon)
\right)
=
\mathcal A_1^\triangle
\left(
\pi_\#(\upsilon)
\right).
\]
Together with preservation of the canonical boundary, this
gives
\[
\pi_\#
\left(
\mathcal F_1^\triangle(\upsilon)
\right)
=
\mathcal F_1^\triangle
\left(
\pi_\#(\upsilon)
\right).
\]
Therefore, the triangle-complete sender sets of
\(\operatorname{adj}_{1,1,2}\),
\(\operatorname{inc}_{1,2}\), and
\(\operatorname{inc}_{2,1}\), as well as all canonical sender
sets, are relabeled bijectively. Hence, for every
\(\rho\in\mathfrak R\),
\begin{equation}
\mathcal S_\rho\!\left(\pi_\#(\sigma)\right)
=
\left\{
\pi_\#(\tau):
\tau\in\mathcal S_\rho(\sigma)
\right\}.
\label{eq:sender_set_correspondence}
\end{equation}


We prove by induction over \(\ell\) that
\begin{align}
\mathbf h_{\pi_\#(\sigma)}^{\prime(\ell)}
&=
\mathbf h_\sigma^{(\ell)},
\label{eq:path_induction_claim}\\
\mathbf e_{\pi_\#(\sigma),\pi_\#(\tau)}
^{\prime(\ell,\rho)}
&=
\mathbf e_{\sigma,\tau}^{(\ell,\rho)},
\label{eq:relation_induction_claim}\\
\mathbf r_{\pi(i)}^{\prime(\ell)}
&=
Q\mathbf r_i^{(\ell)}+\mathbf a.
\label{eq:coordinate_induction_claim}
\end{align}
Equation~\eqref{eq:relation_induction_claim} applies to the same-rank
geometric relations for which relation states are maintained. The first
two equations mean that feature values remain unchanged while their path
indices are relabeled; hence, the corresponding feature collections are
permutation-equivariant and \(\mathrm{E}(3)\)-invariant.

\paragraph{Initialization.}
By Proposition~1, 
\[
\mathbf h_{\pi_\#(\sigma)}^{\prime(0)}
=
\Phi_{\operatorname{rk}(\sigma)}
\left(
\pi_\#(\sigma);
\mathbf Z',\mathbf R'
\right)
=
\Phi_{\operatorname{rk}(\sigma)}
\left(
\sigma;\mathbf Z,\mathbf R
\right)
=
\mathbf h_\sigma^{(0)}.
\]
For every same-rank geometric relation, Proposition~2
similarly gives
\[
\mathbf e_{\pi_\#(\sigma),\pi_\#(\tau)}
^{\prime(0,\rho)}
=
\mathbf e_{\sigma,\tau}^{(0,\rho)}.
\]
The coordinate claim at layer \(0\) follows directly from
Equation~\eqref{eq:joint_symmetry_action}. Thus, Equations~\eqref{eq:path_induction_claim},
\eqref{eq:relation_induction_claim}, and~\eqref{eq:coordinate_induction_claim}
hold initially.

\paragraph{Relation transformation and message construction.}
Assume that the induction claims hold at layer \(\ell\). For a same-rank
relation, the current relation state is projected as
\[
\widetilde{\mathbf e}_{\sigma,\tau}^{(\ell,\rho)}
=
\chi_\rho^{(\ell)}
\left(
\mathbf e_{\sigma,\tau}^{(\ell,\rho)}
\right).
\]
Since \(\chi_\rho^{(\ell)}\) is shared across all instances of type
\(\rho\), Equation~\eqref{eq:relation_induction_claim} implies
\begin{equation}
\widetilde{\mathbf e}_{\pi_\#(\sigma),\pi_\#(\tau)}
^{\prime(\ell,\rho)}
=
\widetilde{\mathbf e}_{\sigma,\tau}^{(\ell,\rho)}.
\label{eq:projected_relation_invariance}
\end{equation}

For same-rank relations, the message is
\[
\mathbf m_{\sigma,\tau}^{(\ell,\rho)}
=
\psi_\rho^{(\ell)}
\left(
\mathbf h_\sigma^{(\ell)},
\mathbf h_\tau^{(\ell)},
\widetilde{\mathbf e}_{\sigma,\tau}^{(\ell,\rho)}
\right).
\]
Using
Equations~\eqref{eq:path_induction_claim} and ~\eqref{eq:projected_relation_invariance}
and parameter sharing gives
\begin{equation}
\mathbf m_{\pi_\#(\sigma),\pi_\#(\tau)}
^{\prime(\ell,\rho)}
=
\mathbf m_{\sigma,\tau}^{(\ell,\rho)}.
\label{eq:same_rank_message_invariance}
\end{equation}

For a cross-rank relation, including canonical boundary and coboundary incidences and the
triangle-complete rank-\(1\)--rank-\(2\) communication defined in
Appendix~\ref{app:relation_inventory}, no geometric relation
state is used:
\[
\mathbf m_{\sigma,\tau}^{(\ell,\rho)}
=
\psi_\rho^{(\ell)}
\left(
\mathbf h_\sigma^{(\ell)},
\mathbf h_\tau^{(\ell)}
\right).
\]
The path-state induction hypothesis therefore yields the same equality,
\[
\mathbf m_{\pi_\#(\sigma),\pi_\#(\tau)}
^{\prime(\ell,\rho)}
=
\mathbf m_{\sigma,\tau}^{(\ell,\rho)}.
\]
Hence, the message equality holds for every
\(\rho\in\mathfrak R\).

\paragraph{Relation-wise aggregation and path update.}
For each relation type \(\rho\), define
\[
\mathbf M_\sigma^{(\ell,\rho)}
=
\sum_{\tau\in\mathcal S_\rho(\sigma)}
\mathbf m_{\sigma,\tau}^{(\ell,\rho)}.
\]
Using the sender-set bijection in
Equation~\eqref{eq:sender_set_correspondence} and message equality gives
\begin{align}
\mathbf M_{\pi_\#(\sigma)}^{\prime(\ell,\rho)}
&=
\sum_{\tau'\in
\mathcal S_\rho(\pi_\#(\sigma))}
\mathbf m_{\pi_\#(\sigma),\tau'}^{\prime(\ell,\rho)}
\nonumber\\
&=
\sum_{\tau\in\mathcal S_\rho(\sigma)}
\mathbf m_{\pi_\#(\sigma),\pi_\#(\tau)}
^{\prime(\ell,\rho)}
\nonumber\\
&=
\sum_{\tau\in\mathcal S_\rho(\sigma)}
\mathbf m_{\sigma,\tau}^{(\ell,\rho)}
=
\mathbf M_\sigma^{(\ell,\rho)}.
\label{eq:relation_aggregate_invariance}
\end{align}
The combined relation input therefore satisfies
\begin{equation}
\bigoplus_{\rho\in\mathfrak R}
\mathbf M_{\pi_\#(\sigma)}^{\prime(\ell,\rho)}
=
\bigoplus_{\rho\in\mathfrak R}
\mathbf M_{\sigma}^{(\ell,\rho)},
\label{eq:combined_aggregate_invariance}
\end{equation}
provided \(\bigoplus\) uses a predefined ordering of relation types.

Applying the rank-specific update in
Section~4.3 then gives
\begin{align}
\mathbf h_{\pi_\#(\sigma)}^{\prime(\ell+1)}
&=
\beta_{\operatorname{rk}(\sigma)}^{(\ell)}
\left(
\mathbf h_{\pi_\#(\sigma)}^{\prime(\ell)},
\bigoplus_{\rho\in\mathfrak R}
\mathbf M_{\pi_\#(\sigma)}^{\prime(\ell,\rho)}
\right)
\nonumber\\
&=
\beta_{\operatorname{rk}(\sigma)}^{(\ell)}
\left(
\mathbf h_{\sigma}^{(\ell)},
\bigoplus_{\rho\in\mathfrak R}
\mathbf M_{\sigma}^{(\ell,\rho)}
\right)
=
\mathbf h_\sigma^{(\ell+1)}.
\label{eq:next_path_state}
\end{align}
Thus, the path-state induction claim holds at layer \(\ell+1\).

\paragraph{Relation-state update for force field prediction.}
When coordinates remain fixed, each same-rank relation state is optionally
refined at a non-final layer using
\[
a_{\sigma,\tau}^{(\ell,\rho)}
=
f_{e,\rho}^{(\ell)}
\left(
\widetilde{\mathbf e}_{\sigma,\tau}^{(\ell,\rho)}
\right),
\]
and
\[
\mathbf e_{\sigma,\tau}^{(\ell+1,\rho)}
=
\mathbf e_{\sigma,\tau}^{(\ell,\rho)}
+
a_{\sigma,\tau}^{(\ell,\rho)}
\widetilde{\mathbf e}_{\sigma,\tau}^{(\ell,\rho)}.
\]
Since the projected relation features agree by
Equation~\eqref{eq:projected_relation_invariance}, the scalar attention scores satisfy
\[
a_{\pi_\#(\sigma),\pi_\#(\tau)}^{\prime(\ell,\rho)}
=
a_{\sigma,\tau}^{(\ell,\rho)}.
\]
Together with Equation~\eqref{eq:relation_induction_claim}, this yields
\begin{equation}
\mathbf e_{\pi_\#(\sigma),\pi_\#(\tau)}
^{\prime(\ell+1,\rho)}
=
\mathbf e_{\sigma,\tau}^{(\ell+1,\rho)}.
\label{eq:refined_relation_invariance}
\end{equation}
If refinement is disabled, the relation state is simply retained, and the
same conclusion is immediate.

\paragraph{Coordinate update for position prediction.}

From the induction hypothesis,
\[
\mathbf r_{\pi(i)}^{\prime(\ell)}
-
\mathbf r_{\pi(j)}^{\prime(\ell)}
=
Q
\left(
\mathbf r_i^{(\ell)}-\mathbf r_j^{(\ell)}
\right),
\]
while the atom-to-atom messages and the outputs of
\(\xi^{(\ell)}\) are invariant. Hence, the geometric increment satisfies
\begin{equation}
\Delta\mathbf r_{\pi(i),\mathrm{geo}}^{\prime(\ell)}
=
Q\Delta\mathbf r_{i,\mathrm{geo}}^{(\ell)}.
\label{eq:geometric_increment_equivariance}
\end{equation}

When velocities are unavailable, the coordinate update is
\[
\mathbf r_i^{(\ell+1)}
=
\mathbf r_i^{(\ell)}
+
\Delta\mathbf r_{i,\mathrm{geo}}^{(\ell)}.
\]
Therefore,
\begin{align}
\mathbf r_{\pi(i)}^{\prime(\ell+1)}
&=
\mathbf r_{\pi(i)}^{\prime(\ell)}
+
\Delta\mathbf r_{\pi(i),\mathrm{geo}}^{\prime(\ell)}
\nonumber\\
&=
Q\mathbf r_i^{(\ell)}+\mathbf a
+
Q\Delta\mathbf r_{i,\mathrm{geo}}^{(\ell)}
\nonumber\\
&=
Q\mathbf r_i^{(\ell+1)}+\mathbf a.
\label{eq:position_only_update_equivariance}
\end{align}

When an input velocity is available, the layer computes
\begin{equation}
\mathbf v_i^{(\ell+1)}
=
\phi_v^{(\ell)}
\left(
\mathbf h_i^{(\ell)}
\right)
\mathbf v_i
+
\Delta\mathbf r_{i,\mathrm{geo}}^{(\ell)}.
\label{eq:velocity_update_proof}
\end{equation}
Since \(\mathbf h_i^{(\ell)}\) is invariant,
\(\mathbf v_{\pi(i)}^{\prime}
=Q\mathbf v_i\), and
\(\Delta\mathbf r_{\pi(i),\mathrm{geo}}^{\prime(\ell)}
=
Q\Delta\mathbf r_{i,\mathrm{geo}}^{(\ell)}\), we obtain
\begin{align}
\mathbf v_{\pi(i)}^{\prime(\ell+1)}
&=
\phi_v^{(\ell)}
\left(
\mathbf h_{\pi(i)}^{\prime(\ell)}
\right)
\mathbf v_{\pi(i)}^{\prime}
+
\Delta\mathbf r_{\pi(i),\mathrm{geo}}^{\prime(\ell)}
\nonumber\\
&=
\phi_v^{(\ell)}
\left(
\mathbf h_i^{(\ell)}
\right)
Q\mathbf v_i
+
Q\Delta\mathbf r_{i,\mathrm{geo}}^{(\ell)}
\nonumber\\
&=
Q
\left[
\phi_v^{(\ell)}
\left(
\mathbf h_i^{(\ell)}
\right)
\mathbf v_i
+
\Delta\mathbf r_{i,\mathrm{geo}}^{(\ell)}
\right]
\nonumber\\
&=
Q\mathbf v_i^{(\ell+1)}.
\label{eq:velocity_update_equivariance}
\end{align}
Using
\(
\mathbf r_i^{(\ell+1)}
=
\mathbf r_i^{(\ell)}
+
\mathbf v_i^{(\ell+1)}
\),
we similarly obtain
\begin{align}
\mathbf r_{\pi(i)}^{\prime(\ell+1)}
&=
\mathbf r_{\pi(i)}^{\prime(\ell)}
+
\mathbf v_{\pi(i)}^{\prime(\ell+1)}
\nonumber\\
&=
Q\mathbf r_i^{(\ell)}+\mathbf a
+
Q\mathbf v_i^{(\ell+1)}
\nonumber\\
&=
Q\mathbf r_i^{(\ell+1)}+\mathbf a.
\label{eq:coordinate_equivariance_with_velocity}
\end{align}
This proves the velocity component of Theorem~3 for the
layer-local input--output map. 
Thus, each layer-generated velocity is equivariant,
and the coordinate induction claim holds at layer \(\ell+1\).


\paragraph{Recomputation of relation features.}
When coordinates are updated, all coordinate-dependent same-rank
invariant descriptors and their encoded relation states are recomputed
from \(\mathbf R^{(\ell+1)}\). By
Equations~\eqref{eq:position_only_update_equivariance} and~\eqref{eq:coordinate_equivariance_with_velocity}, as applicable, together with Proposition~2,
the recomputed relation states satisfy
\[
\mathbf e_{\pi_\#(\sigma),\pi_\#(\tau)}
^{\prime(\ell+1,\rho)}
=
\mathbf e_{\sigma,\tau}^{(\ell+1,\rho)}.
\]
Coordinate-independent relation states are retained and therefore
preserve the induction claim directly.



\paragraph{Path-reversal consistency.}
Let \(\operatorname{rev}(\sigma)\) denote the reversal of a stored path.
By Proposition~1,
\[
\mathbf h_{\operatorname{rev}(\sigma)}^{(0)}
=
\mathbf h_\sigma^{(0)},
\]
and Proposition~2 gives
\[
\mathbf e_{\operatorname{rev}(\sigma),\tau}^{(0,\rho)}
=
\mathbf e_{\sigma,\tau}^{(0,\rho)}
=
\mathbf e_{\sigma,\operatorname{rev}(\tau)}^{(0,\rho)}.
\]
Path reversal preserves path rank and the underlying boundary,
coboundary, and same-rank adjacency incidences. Under semantic role
resolution, corresponding reversed relations retain the same relation
type and geometric feature. Therefore, reversed and unreversed paths
receive the same corresponding messages. For the triangle-complete rank-\(2\) support defined in
Appendix~\ref{app:relation_inventory}, reversing
\(\upsilon=(i,j,k)\) gives
\(\operatorname{rev}(\upsilon)=(k,j,i)\). The associated
triangle-completion sets satisfy
\[
\mathcal A_1^\triangle
\bigl(
\operatorname{rev}(\upsilon)
\bigr)
=
\left\{
\operatorname{rev}(\eta):
\eta\in\mathcal A_1^\triangle(\upsilon)
\right\}.
\]
Because rank-\(1\) paths are identified with their reversals, these sets
represent the same stored rank-\(1\) path class. The canonical pair
faces are exchanged under the same identification, and therefore
\(\mathcal F_1^\triangle(\operatorname{rev}(\upsilon))\) and
\(\mathcal F_1^\triangle(\upsilon)\) represent the same support up to
path reversal. Moreover, \(\theta_{kji}=\theta_{ijk}\). Hence, the triangle-complete
sender sets and their coface-level descriptor are
path-reversal-consistent. Relation-wise summation,
\(\bigoplus\), and the rank-shared update functions preserve equality at
every layer. Consequently,
\begin{equation}
\mathbf h_{\operatorname{rev}(\sigma)}^{(\ell)}
=
\mathbf h_\sigma^{(\ell)},
\qquad
\mathbf e_{\operatorname{rev}(\sigma),\tau}^{(\ell,\rho)}
=
\mathbf e_{\sigma,\tau}^{(\ell,\rho)}
=
\mathbf e_{\sigma,\operatorname{rev}(\tau)}^{(\ell,\rho)}.
\label{eq:path_reversal_consistency}
\end{equation}
Since path reversal changes neither the atomic coordinates nor velocities,
it leaves the geometric increments, velocity updates, and coordinate
updates unchanged.

\paragraph{Energy and force readout.}
The predicted energy is
\begin{equation}
\widehat E_\theta
=
\sum_{r=0}^{3}
\sum_{\sigma\in\mathcal P_r}
\sum_{\ell=1}^{L}
\rho_r^{(\ell)}
\left(
\mathbf h_\sigma^{(\ell)}
\right).
\label{eq:proof_energy_readout}
\end{equation}
Every summand is \(\mathrm{E}(3)\)-invariant. Atom relabeling induces a bijection of
each \(\mathcal P_r\), so summing over all paths removes the induced path
ordering. Hence,
\begin{equation}
\widehat E_\theta
\left(
\mathbf Z',\mathbf R'
\right)
=
\widehat E_\theta
\left(
\mathbf Z,\mathbf R
\right).
\label{eq:energy_invariance}
\end{equation}
The predicted forces are
\[
\widehat{\mathbf F}_i
=
-\nabla_{\mathbf r_i}\widehat E_\theta.
\]
Differentiating
Equation~\eqref{eq:energy_invariance} and using \(Q^{-1}=Q^\top\) gives
\begin{equation}
\widehat{\mathbf F}_{\pi(i)}
\left(
\mathbf Z',\mathbf R'
\right)
=
Q\widehat{\mathbf F}_i
\left(
\mathbf Z,\mathbf R
\right).
\label{eq:force_equivariance}
\end{equation}
Because the force is defined as an energy gradient, it is conservative.

\paragraph{Future position prediction readout.}
For future position prediction, the output layer directly returns
\[
\widehat{\mathbf R}
=
\mathbf R^{(L)}.
\]
Applying the corresponding coordinate-equivariance
identity, Equation~\eqref{eq:position_only_update_equivariance}
or Equation~\eqref{eq:coordinate_equivariance_with_velocity},
as applicable, at every layer yields
\begin{equation}
\widehat{\mathbf r}'_{\pi(i)}
=
Q\widehat{\mathbf r}_i+\mathbf a.
\label{eq:trajectory_output_equivariance}
\end{equation}
Therefore, the predicted position is jointly permutation- and
\(\mathrm{E}(3)\)-equivariant.

Combining the preceding results proves that every \method layer preserves
the required atom-permutation, \(\mathrm{E}(3)\), and path-reversal symmetries. 
The energy output is permutation- and
\(\mathrm{E}(3)\)-invariant, whereas the energy-derived
forces, layer-generated velocity-type outputs, and directly
predicted coordinates are permutation- and
\(\mathrm{E}(3)\)-equivariant.

\end{proof}

\subsection{Primitive Interaction Orders}
\label{app:primitive_interaction_orders}

For a path
\(\sigma=(i_0,\ldots,i_r)\), let
\[
\operatorname{At}(\sigma)
=
\{i_0,\ldots,i_r\}
\]
denote its atomic support. Consider a typed relation instance with
receiver \(\sigma\), sender \(\tau\), and, when applicable, a mediating
path \(\upsilon\). We define its primitive atomic support as
\begin{equation}
\Omega(\sigma,\tau;\upsilon)
=
\operatorname{At}(\sigma)
\cup
\operatorname{At}(\tau)
\cup
\operatorname{At}(\upsilon),
\label{eq:primitive_atomic_support}
\end{equation}
where the mediator term is omitted when no explicit mediator is
required. Its primitive interaction order is
\begin{equation}
q(\sigma,\tau;\upsilon)
=
\left|
\Omega(\sigma,\tau;\upsilon)
\right|.
\label{eq:primitive_interaction_order}
\end{equation}
This definition counts the distinct atoms required to specify one typed
relation instance, including its topological roles and geometric
descriptor.

\begin{proposition}
\label{prop:primitive_interaction_orders}
The primitive interaction orders of
\[
\operatorname{adj}_{0,0,1},
\operatorname{adj}_{1,1,0},
\operatorname{adj}_{1,1,2},
\operatorname{adj}_{2,2,1},
\operatorname{adj}_{2,2,3},
\operatorname{adj}_{3,3,2}
\]
are \(2,3,3,4,4,\) and \(5\), respectively. The order of
\(\operatorname{adj}_{1,1,2}\) remains \(3\) under the
triangle-complete rank-\(2\) support.
\end{proposition}

\begin{proof}
For \(\operatorname{adj}_{0,0,1}\), the receiver and sender are atoms
\((i)\) and \((j)\), mediated by the rank-\(1\) pair \((i,j)\).
Therefore,
\[
\Omega
=
\{i,j\},
\qquad
q=2.
\]

For \(\operatorname{adj}_{1,1,0}\), two rank-\(1\) paths share one atom.
Writing them as
\(\sigma=(i,j)\) and \(\tau=(j,k)\), their shared rank-\(0\) mediator is
\((j)\), and
\[
\Omega
=
\{i,j,k\},
\qquad
q=3.
\]

For \(\operatorname{adj}_{1,1,2}\), the mediating path is
\(\upsilon=(i,j,k)\). By
Appendix~\ref{app:relation_inventory}, every participating
rank-\(1\) path belongs to
\[
\mathcal F_1^\triangle(\upsilon)
\subseteq
\{(i,j),(j,k),(i,k)\}.
\]
Hence, both canonical and triangle-completion instances are supported
on the same three atoms:
\[
\Omega=\{i,j,k\},
\qquad
q=3.
\]
Conditional triangle completion changes the architectural
connectivity but introduces neither an additional atom nor a
higher primitive interaction order.

For a proper
\(\operatorname{adj}_{2,2,1}\) instance, the participating rank-\(2\)
paths can be written as
\[
\sigma=(i,j,k),
\qquad
\tau=(j,k,l),
\]
with shared rank-\(1\) path \((j,k)\). Thus,
\[
\Omega
=
\{i,j,k,l\},
\qquad
q=4.
\]
For an improper instance, the paths can be written as
\[
\sigma=(k,i,j),
\qquad
\tau=(l,i,j),
\]
where \(i\) is the common center and \((i,j)\) is the shared
bond. Its support is again
\[
\Omega
=
\{i,j,k,l\},
\qquad
q=4.
\]

For \(\operatorname{adj}_{2,2,3}\), the common rank-\(3\) coface is
\(\upsilon=(i,j,k,l)\), whose two endpoint-truncated rank-\(2\) faces
participate in the relation. Therefore,
\[
\Omega
=
\{i,j,k,l\},
\qquad
q=4.
\]

Finally, for \(\operatorname{adj}_{3,3,2}\), the two rank-\(3\) paths
share a rank-\(2\) path
\(\nu=(j,k,l)\) and contribute distinct outside atoms \(i\) and \(m\).
Consequently,
\[
\Omega
=
\{i,j,k,l,m\},
\qquad
q=5.
\]
This argument applies to both the counter-oriented and co-oriented
five-body subclasses.
\end{proof}

\begin{corollary}
\label{cor:incidence_interaction_orders}
The primitive interaction orders of
\[
\operatorname{inc}_{0,1},
\operatorname{inc}_{1,0},
\operatorname{inc}_{1,2},
\operatorname{inc}_{2,1},
\operatorname{inc}_{2,3},
\operatorname{inc}_{3,2}
\]
are \(2,2,3,3,4,\) and \(4\), respectively. The triangle-completion instances of
\(\operatorname{inc}_{1,2}\) and
\(\operatorname{inc}_{2,1}\) remain three-body because the
endpoint pair and its rank-\(2\) mediator are supported on
the same atom set \(\{i,j,k\}\).
\end{corollary}

\begin{proof}
The result follows by counting the union of the atomic
supports of each incident path pair. The rank-\(0\)--rank-\(1\)
relations involve two atoms, the rank-\(1\)--rank-\(2\)
relations involve three atoms, and the rank-\(2\)--rank-\(3\)
relations involve four atoms. Under triangle completion, an
endpoint pair and its rank-\(2\) mediator remain supported on
the same atom set \(\{i,j,k\}\), so the corresponding
interaction order remains \(3\).
\end{proof}

The primitive interaction order is a relation-local structural
quantity. It characterizes the number of distinct atoms involved in one
typed message instance and should not be interpreted as the effective
body order or receptive field of the complete multi-layer network.

\section{Detailed Model Architecture}
This section specifies the path lifting, relation instances, topological
role resolution, rank-wise path initialization and execution order used by \method. It complements the
definitions in Section~4.

\subsection{Exact Path Lifting}
\label{app:path_lifting}

Let \(G_{\mathrm{bond}}=(V,\mathcal E_{\mathrm{bond}})\) be the covalent
molecular graph and let
\[
\mathcal E_{\mathrm{cut}}
=
\bigl\{
\{i,j\}\subseteq V:
i\neq j,\ d_{ij}\leq r_{\mathrm{cut}}
\bigr\}.
\]
The lifted path sets are
\begin{equation}
\begin{aligned}
\mathcal P_0
&=
\bigl\{(i):i\in V\bigr\},
\nonumber\\
\mathcal P_1
&=
\bigl\{(i,j):
\{i,j\}\in
\mathcal E_{\mathrm{bond}}\cup\mathcal E_{\mathrm{cut}}
\bigr\},\\
\mathcal P_r
&=
\left\{
(i_0,\ldots,i_r):
\begin{array}{l}
\{i_{s-1},i_s\}\in\mathcal E_{\mathrm{bond}},
\quad s=1,\ldots,r,\\
i_a\neq i_b,\quad a\neq b
\end{array}
\right\}, \\
&\qquad \qquad r\in\{2,3\},
\end{aligned}
\end{equation}
where
\[
(i_0,\ldots,i_r)
\sim
(i_r,\ldots,i_0)
\]
identifies a path with its reversal. We then store only one deterministic representative of each
path-reversal class. Thus, non-bonded cutoff
connections contribute pair cells but are not extended into angle or
torsion paths. This preserves the covalent force field interpretation of
\(\mathcal P_2\) and \(\mathcal P_3\) while avoiding path enumeration over
the denser cutoff graph.

For \(\sigma=(i_0,\ldots,i_r)\), its two immediate faces are
\[
\partial_{\mathrm L}\sigma=(i_1,\ldots,i_r),
\qquad
\partial_{\mathrm R}\sigma=(i_0,\ldots,i_{r-1}).
\]
The stored complex therefore satisfies endpoint-truncation closure.
Only one deterministic representative of each reversal class is stored;
all path and relation encoders are constructed to be independent of
which representative is selected.

\subsection{Typed Relation Inventory}
\label{app:relation_inventory}

For each receiver path \(\sigma\), a relation
\(\rho\in\mathfrak R\) specifies a sender set
\(\mathcal S_\rho(\sigma)\). Same-rank relations are organized
according to lower- and upper-adjacency semantics, whereas cross-rank
relations propagate information between consecutive path ranks. For
most relation types, these sender sets coincide with the canonical
boundary, coboundary, and adjacency neighborhoods introduced in
Section~3. Rank-\(2\)-mediated communication additionally uses the
conditional triangle-completion construction defined below. 

\paragraph{Triangle-complete rank-\(2\) support.}
Consider a rank-\(2\) path
\(\upsilon=(i,j,k)\in\mathcal P_2\). Its canonical rank-\(1\)
boundary is
\begin{equation}
\mathcal B(\upsilon)
=
\{(i,j),(j,k)\}.
\label{eq:canonical_rank2_boundary}
\end{equation}
This boundary exposes the two consecutive pair paths defining the
ordered angle. However, when the endpoint pair \((i,k)\) also belongs
to \(\mathcal P_1\), the same three atoms form a closed triangle in the
local pair graph. Restricting communication to
\(\mathcal B(\upsilon)\) would leave this already existing pair state
outside the direct rank-\(2\)-mediated interaction.

We therefore define the conditional triangle-completion set
\begin{equation}
\mathcal A_1^{\triangle}(\upsilon)
=
\begin{cases}
\{(i,k)\},
& (i,k)\in\mathcal P_1,\\
\varnothing,
& (i,k)\notin\mathcal P_1,
\end{cases}
\label{eq:rank2_triangle_completion}
\end{equation}
and the triangle-complete rank-\(1\) support
\begin{equation}
\mathcal F_1^{\triangle}(\upsilon)
=
\mathcal B(\upsilon)
\cup
\mathcal A_1^{\triangle}(\upsilon).
\label{eq:triangle_complete_rank2_support}
\end{equation}
Equivalently,
\begin{equation}
\mathcal F_1^{\triangle}(\upsilon)
=
\begin{cases}
\{(i,j),(j,k)\},
& (i,k)\notin\mathcal P_1,\\
\{(i,j),(j,k),(i,k)\},
& (i,k)\in\mathcal P_1.
\end{cases}
\label{eq:triangle_complete_support_cases}
\end{equation}
The construction is conditional and introduces neither a new atom pair
nor a dense clique closure: it only exposes an endpoint pair that is
already present in the lifted rank-\(1\) domain. Moreover,
\(\mathcal B(\upsilon)\) remains the canonical topological boundary of
\(\upsilon\), whereas
\(\mathcal F_1^{\triangle}(\upsilon)\) is an architectural support used
by selected message-passing relations.

The coface-conditioned relation
\(\operatorname{adj}_{1,1,2}\) connects distinct rank-\(1\) paths in
this support:
\begin{equation}
\begin{aligned}
\mathcal S_{\operatorname{adj}_{1,1,2}}(\sigma)
=
\big\{
\tau\in\mathcal P_1:
\exists\,\upsilon\in\mathcal P_2
\text{ such that }\\
\sigma,\tau\in
\mathcal F_1^{\triangle}(\upsilon),
\sigma\neq\tau
\big\}.
\end{aligned}
\label{eq:triangle_complete_rank1_upper_sender_set}
\end{equation}
All relation instances mediated by the same rank-\(2\) path
\(\upsilon=(i,j,k)\) use its central angle
$\gamma_{\sigma,\tau\mid\upsilon}
=
\theta(\upsilon)
=
\theta_{ijk}$
as a shared coface-level descriptor. Thus, a message involving the
endpoint pair \((i,k)\) is conditioned on the angular context represented
by \(\upsilon\). The quantity \(\theta_{ijk}\) should not be interpreted
as the pair-specific angle directly formed by every receiver--sender
pair.
At the same-rank level, this construction exposes every existing pair
state on the same three atoms to the shared coface-conditioned angular
context represented by \(\upsilon\). Canonical and
triangle-completion instances remain supported on
\(\{i,j,k\}\) and therefore retain primitive interaction order \(3\). 

\paragraph{Triangle-complete cross-rank communication.}
The same architectural support is used for communication between
rank-\(1\) and rank-\(2\) paths. For a rank-\(1\) receiver \(\sigma\),
the canonical and triangle-completion sender sets are
\begin{align}
\mathcal S_{\operatorname{inc}_{1,2}}^{\mathrm{can}}(\sigma)
&=
\left\{
\upsilon\in\mathcal P_2:
\sigma\in\mathcal B(\upsilon)
\right\},
\label{eq:canonical_incidence_12}\\
\mathcal S_{\operatorname{inc}_{1,2}}^{\triangle}(\sigma)
&=
\left\{
\upsilon\in\mathcal P_2:
\sigma\in\mathcal A_1^{\triangle}(\upsilon)
\right\}.
\label{eq:triangle_completion_incidence_12}
\end{align}
Their union gives the computational sender set
\begin{equation}
\mathcal S_{\operatorname{inc}_{1,2}}(\sigma)
=
\mathcal S_{\operatorname{inc}_{1,2}}^{\mathrm{can}}(\sigma)
\cup
\mathcal S_{\operatorname{inc}_{1,2}}^{\triangle}(\sigma).
\label{eq:triangle_complete_incidence_12}
\end{equation}
The reverse relation
\(\operatorname{inc}_{2,1}\) is defined analogously:
\begin{equation}
\mathcal S_{\operatorname{inc}_{2,1}}(\upsilon)
=
\mathcal F_1^{\triangle}(\upsilon).
\label{eq:triangle_complete_incidence_21}
\end{equation}
Only the canonical components are boundary or coboundary incidences in
the strict path-complex sense. The triangle-completion components are
architectural coface-mediated extensions grouped under the same
direction-specific relation keys. Accordingly, the boundary and
coboundary description in the main text specifies the canonical
incidence backbone, while
Equations~\eqref{eq:canonical_incidence_12}--%
\eqref{eq:triangle_complete_incidence_21}
give the complete rank-\(2\)-specific computational support used in all
reported experiments. Likewise, only pairs of canonical faces
constitute strict upper adjacency; instances involving the endpoint pair
are coface-mediated architectural extensions of
\(\operatorname{adj}_{1,1,2}\).
Together with the triangle-complete same-rank relation, these
cross-rank sender sets provide direct two-way communication between the
angle-path state and every existing pair state on the same three atoms.
In particular, an endpoint-pair state may carry its own radial,
chemical, bonded/non-bonded, and previously propagated context, which
would otherwise reach the rank-\(2\) path only through a longer
sequence of messages.


The full model uses this triangle-complete rank-2 support.
Table~\ref{tab:complete_epic_relations} summarizes the complete relation
inventory.

\begin{table*}[!ht]
\centering
\small
\setlength{\tabcolsep}{3.5pt}
\begin{tabular}{llllll}
\toprule
Relation
& Receiver--sender
& Membership condition
& Interaction order
& Geometry
& Interpretation \\
\midrule

\(\operatorname{adj}_{0,0,1}\)
& \(0\leftarrow0\)
& \(\tau\in\mathcal N_{\uparrow}(\sigma)\)
& \(2\)
& \(d_{ij}\)
& pairwise \\

\(\operatorname{adj}_{1,1,0}\)
& \(1\leftarrow1\)
& \(\tau\in\mathcal N_{\downarrow}(\sigma)\)
& \(3\)
& \(\theta_{ijk}\)
& shared-atom angle \\

\(\operatorname{adj}_{1,1,2}\)
&
\(1\leftarrow 1\)
&
\(\exists\,\upsilon\in\mathcal P_2:
  \sigma,\tau\in\mathcal F_1^{\triangle}(\upsilon),
  \ \sigma\neq\tau\)
&
\(3\)
&
\(\theta_{ijk}\)
&
coface-conditioned angle
\\

\(\operatorname{adj}_{2,2,1}\)
& \(2\leftarrow2\)
& \(\tau\in\mathcal N_{\downarrow}(\sigma)\)
& \(4\)
& \(\phi_{ijkl}\) or \(\alpha_{ijkl}\)
& proper or improper \\

\(\operatorname{adj}_{2,2,3}\)
& \(2\leftarrow2\)
& \(\tau\in\mathcal N_{\uparrow}(\sigma)\)
& \(4\)
& \(\phi_{ijkl}\)
& common torsion-path coface \\

\(\operatorname{adj}_{3,3,2}\)
& \(3\leftarrow3\)
& \(\tau\in\mathcal N_{\downarrow}(\sigma)\)
& \(5\)
& \(\omega_{ijklm}\)
& counter-/co-oriented five-body \\
\midrule

\(\operatorname{inc}_{0,1}\)
& \(0\leftarrow1\)
& \(\sigma\in\mathcal B(\tau)\)
& \(2\)
& none
& pair-to-atom incidence \\

\(\operatorname{inc}_{1,0}\)
& \(1\leftarrow0\)
& \(\tau\in\mathcal B(\sigma)\)
& \(2\)
& none
& atom-to-pair incidence \\

\(\operatorname{inc}_{1,2}\)
&
\(1\leftarrow 2\)
&
\(\sigma\in\mathcal F_1^{\triangle}(\tau)\)
&
\(3\)
&
none
&
angle-to-pair support
\\


\(\operatorname{inc}_{2,1}\)
&
\(2\leftarrow 1\)
&
\(\tau\in\mathcal F_1^{\triangle}(\sigma)\)
&
\(3\)
&
none
&
pair-to-angle support
\\

\(\operatorname{inc}_{2,3}\)
& \(2\leftarrow3\)
& \(\sigma\in\mathcal B(\tau)\)
& \(4\)
& none
& torsion-to-angle incidence \\

\(\operatorname{inc}_{3,2}\)
& \(3\leftarrow2\)
& \(\tau\in\mathcal B(\sigma)\)
& \(4\)
& none
& angle-to-torsion incidence \\
\midrule

\multicolumn{6}{p{0.96\textwidth}}{\small
The first and second indices of
\(\operatorname{inc}_{r,s}\) denote the receiver and sender ranks,
respectively. The complete incidence inventory is
\(\{
\operatorname{inc}_{0,1},
\operatorname{inc}_{1,0},
\operatorname{inc}_{1,2},
\operatorname{inc}_{2,1},
\operatorname{inc}_{2,3},
\operatorname{inc}_{3,2}
\}.\)
Geometric relation states are assigned only to same-rank relations;
cross-rank messages are constructed directly from the receiver and
sender path states. For rank-\(2\)-mediated communication,
\(\operatorname{adj}_{1,1,2}\),
\(\operatorname{inc}_{1,2}\), and
\(\operatorname{inc}_{2,1}\) use
\(\mathcal F_1^{\triangle}\), which conditionally exposes an already
existing endpoint pair. All remaining relations use canonical path
faces and cofaces.}
\\
\bottomrule
\end{tabular}
\caption{
Complete typed relation inventory of \method. Same-rank relations encode
pairwise, angular, proper- and improper-torsion, and selected five-body
interactions. For rank-\(2\)-mediated communication, the architecture
conditionally exposes an already existing endpoint pair, thereby
providing triangle-complete communication without altering the
canonical path-complex boundary.
}
\label{tab:complete_epic_relations}
\end{table*}

\paragraph{Overlapping typed relations.}
A pair of paths may satisfy more than one relation type. For example,
two rank-\(1\) paths may be related through a shared rank-\(0\) face and
also through a common rank-\(2\) coface. \method retains these instances as
distinct typed messages rather than merging them, because they encode
different topological and geometric contexts.

\subsection{Canonical Topological Role Resolution}
\label{app:canonical_roles}

A stored path orientation is used only as an indexing convention. Before
evaluating a geometric descriptor, \method recovers the semantic atom roles
from path intersections, mediating paths, and endpoint incidences. These
roles depend only on the lifted topology and are therefore precomputed
once.

\paragraph{\textit{\(\operatorname{adj}_{0,0,1}\)}}

For receiver \((i)\) and sender \((j)\), the mediating rank-\(1\) path is
the unordered pair \((i,j)\). The relation geometry is \(d_{ij}\).

\paragraph{\textit{\(\operatorname{adj}_{1,1,0}\)}}
Let \(\sigma\) and \(\tau\) be two rank-\(1\) paths sharing exactly one
atom. Their roles are resolved as
$\{j\}=V(\sigma)\cap V(\tau),
\qquad
\{i\}=V(\sigma)\setminus\{j\},
\qquad
\{k\}=V(\tau)\setminus\{j\}.$
Here, \(j\) is the shared center, while \(i\) and \(k\) are the
receiver- and sender-exclusive atoms, respectively. The resulting
ordered semantic tuple is \((i,j,k)\), independently of the stored
orientations of \(\sigma\) and \(\tau\).

\paragraph{\textit{\(\operatorname{adj}_{1,1,2}\)}}
The mediating coface
\(\upsilon=(i,j,k)\in\mathcal P_2\) uniquely identifies the central atom
\(j\) and the two endpoints \(i,k\). Reversing \(\upsilon\) exchanges
\(i\) and \(k\) but leaves the encoded bond angle unchanged. For triangle-completion instances, the semantic roles are
resolved from the mediating path \(\upsilon\), rather than
from an atom shared by the receiver and sender pair paths.

\paragraph{\textit{\(\operatorname{adj}_{2,2,1}\)}}
Write the receiver and sender angle paths as
\[
\sigma=(a_0,c_A,a_2),
\qquad
\tau=(b_0,c_B,b_2),
\]
where \(c_A\) and \(c_B\) are their respective middle atoms. The relation
is classified topologically before any geometry is evaluated.

If \(c_A\neq c_B\), the relation is proper. The two middle atoms form the
shared bond, and the exclusive terminal atoms are
\[
j\in V(\sigma)\setminus\{c_A,c_B\},
\qquad
l\in V(\tau)\setminus\{c_A,c_B\}.
\]
The canonical proper chain is therefore
\[
(j,c_A,c_B,l).
\]
Reversing either input path may reverse this chain, but does not change
the unoriented proper-torsion encoding.

If \(c_A=c_B=c\), the relation is improper. Besides the common center,
the two paths share one peripheral atom
\[
j\in
\bigl(V(\sigma)\cap V(\tau)\bigr)\setminus\{c\}.
\]
The remaining receiver- and sender-exclusive atoms are
\[
k\in V(\sigma)\setminus\{c,j\},
\qquad
l\in V(\tau)\setminus\{c,j\}.
\]
The canonical improper roles are \((c,j,k,l)\): \(c\) is the central
atom, \(j\) defines the out-of-plane bond \((c,j)\), and \(k,l\) are
the receiver- and sender-exclusive atoms defining the reference plane
with \(c\). The unsigned out-of-plane construction makes the result
independent of interchanging the two participating paths.

\paragraph{\textit{\(\operatorname{adj}_{2,2,3}\)}}
The mediating rank-\(3\) path
\(\upsilon=(i,j,k,l)\) supplies the complete torsion chain. Its two
contiguous rank-\(2\) faces are the participating angle paths. Reversing
\(\upsilon\) maps \((i,j,k,l)\) to \((l,k,j,i)\), under which the
unoriented torsion descriptor is unchanged.

\paragraph{\textit{\(\operatorname{adj}_{3,3,2}\)}}
Let \(\sigma,\tau\in\mathcal P_3\) share the rank-\(2\) path
\(\upsilon\), and define their outside atoms by
\[
o_\sigma\in V(\sigma)\setminus V(\upsilon),
\qquad
o_\tau\in V(\tau)\setminus V(\upsilon).
\]
The attachment atom \(a_\sigma\in V(\upsilon)\) is the atom adjacent to
\(o_\sigma\) in \(\sigma\), and \(a_\tau\) is defined analogously.

If \(a_\sigma\neq a_\tau\), the paths extend from opposite sides of the
shared angle and form the counter-oriented five-body relation. For each
path, \method selects the outer three-atom face containing its outside
atom; the relation compares the two corresponding plane normals.

If \(a_\sigma=a_\tau=a\), the paths extend from the same attachment atom
and form the co-oriented five-body relation. \method compares the plane of
the shared path \(\upsilon\) with the extension plane
\[
(o_\sigma,a,o_\tau).
\]
This construction uses all five atoms; comparing only two terminal
faces would omit one atom of the shared path. Since plane normals enter
through an absolute inner product, their signs and the stored path
orientations do not affect the encoded relation.

All resolved indices, relation subclasses, and mediating-path indices
are cached during preprocessing. Consequently, a forward pass performs
only indexed coordinate gathers and geometric operations, rather than
repeated path intersections or atom-role searches.

\subsection{Rank-Wise Path Initialization}
\label{app:path_features}

For each path \(\sigma\in\mathcal P_r\), \method constructs an initial
invariant representation
\(\mathbf h_\sigma^{(0)}=\Phi_r(\sigma;\mathbf Z,\mathbf R)\) using a
rank-specific encoder. For a rank-\(0\) path \((i)\), the atomic type is
mapped through a learnable embedding followed by an MLP,
\begin{equation}
    \mathbf h_{(i)}^{(0)}
=
\Phi_0(z_i)
=
f_0\!\left(A(z_i)\right).
\end{equation}
For a rank-\(1\) path \((i,j)\), the pair representation depends on the
radial expansion and smooth cutoff envelope of its distance,
\begin{equation}
\begin{aligned}
&\mathbf h_{(i,j)}^{(0)}
=
\Phi_1(i,j)
=
f_1\!\left(f_{\mathrm{cut}}(d_{ij})\operatorname{RBF}(d_{ij})\right),\\
&d_{ij}=\|\mathbf r_i-\mathbf r_j\|_2.   
\end{aligned}
\end{equation}
For a rank-\(2\) path \((i,j,k)\), let \(d_{ij}\) and \(d_{jk}\) be the
two consecutive distances, \(d_{ik}\) the endpoint distance, and
\(c_\theta=\cos\theta_{ijk}\). Its raw feature vector contains
\begin{equation}
\begin{aligned}
    \mathbf q_{ijk}^{(2)}
=
[
d_{ij}+d_{jk},\,
|d_{ij}-d_{jk}|,\,
d_{ij}d_{jk},\,
d_{ik},\,
\bar d_{\mathrm{end}},\, \\
\Delta d_{\mathrm{end}},\,
d_{j,\mathrm{cen}},\,
c_\theta,\,
c_\theta^2,\,
A_{ijk}
],
\end{aligned} 
\end{equation}
where \(\bar d_{\mathrm{end}}\) and \(\Delta d_{\mathrm{end}}\) are,
respectively, the mean and absolute difference of the endpoint-to-centroid
distances, \(d_{j,\mathrm{cen}}\) is the central-atom distance to the
triangle centroid, and \(A_{ijk}\) is the triangle area. We then set
\(\mathbf h_{(i,j,k)}^{(0)}=f_2(\mathbf q_{ijk}^{(2)})\).

For a rank-\(3\) path \((i,j,k,l)\), the raw representation combines
distance, angular, torsional, area, and volume descriptors:
\begin{equation}
    \begin{aligned}
\mathbf q_{ijkl}^{(3)}
=\big[
&d_{jk},\,d_{il},\,
d_{ij}+d_{kl},\,|d_{ij}-d_{kl}|,\,
d_{ik}+d_{jl}, \\ &\,|d_{ik}-d_{jl}|,
c_{\theta_{ijk}}+c_{\theta_{jkl}},\,
|c_{\theta_{ijk}}-c_{\theta_{jkl}}|,\,
c_{\theta_{ijk}}c_{\theta_{jkl}},\, \\
&c_\phi,\,|s_\phi|,
V_{ijkl},\,
A_{ijk}+A_{jkl},\,
|A_{ijk}-A_{jkl}|,\,
A_{\mathrm{quad}}
\big],
\end{aligned}
\end{equation}
where \(c_\phi\) and \(|s_\phi|\) describe the path torsion,
\(V_{ijkl}\) is the absolute tetrahedral volume, and
\(A_{\mathrm{quad}}\) is the area induced by the two path diagonals.
The initial rank-\(3\) state is
\(\mathbf h_{(i,j,k,l)}^{(0)}=f_3(\mathbf q_{ijkl}^{(3)})\).
All coordinates enter only through distances, inner products, norms,
absolute scalar triple products, and symmetrized endpoint statistics.
Consequently, these initial features are \(\mathrm{E}(3)\)-invariant and unchanged
under path reversal.

\subsection{Execution Order of an \method Layer}
\label{app:layer_order}

Let
\(\mathbf H^{(\ell)}\), \(\mathbf E^{(\ell)}\), and
\(\mathbf R^{(\ell)}\) denote the path states, same-rank relation states,
and atomic coordinates entering layer \(\ell\). One \method layer executes
the following operations in order:

\begin{enumerate}

    \item \textbf{Prepare relation geometry.}
    For each same-rank relation, the invariant descriptor
    \(\mathbf g_{\sigma,\tau}^{(\ell,\rho)}\) is obtained from the
    geometry associated with \(\mathbf R^{(\ell)}\). In the
    fixed-coordinate force field mode, these descriptors are computed
    once from the input coordinates. Cross-rank incidences do not carry
    geometric relation states.

    \item \textbf{Project relation states.}
    Each same-rank relation state is mapped into the layer shared
    space:
    \[
    \widetilde{\mathbf e}_{\sigma,\tau}^{(\ell,\rho)}
    =
    \chi_\rho^{(\ell)}
    \left(
    \mathbf e_{\sigma,\tau}^{(\ell,\rho)}
    \right).
    \]

    \item \textbf{Construct messages.}
    For every receiver--sender instance, \method evaluates the corresponding
    relation-specific message. Same-rank messages use both path states
    and the projected relation state, whereas cross-rank incidence
    messages use only the two path states. 

    \item \textbf{Aggregate by relation.}
    Gated messages are summed over the sender set separately for each
    relation:
    \[
    \mathbf M_{\sigma}^{(\ell,\rho)}
    =
    \sum_{\tau\in\mathcal S_\rho(\sigma)}
    \mathbf m_{\sigma,\tau}^{(\ell,\rho)}.
    \]
    The relation-wise aggregates are concatenated in a fixed order for
    each receiver rank.

    \item \textbf{Update path states.}
    Each path is updated using its previous state and all incoming
    relation aggregates through the rank-specific update
    \(\beta_{\operatorname{rk}(\sigma)}^{(\ell)}\), producing
    \(\mathbf H^{(\ell+1)}\).

   \item \textbf{Refine relation states.}
    At a non-final layer, same-rank relation states are optionally
    refined through the invariant residual gate. No relation-state
    refinement is applied after the final message-passing layer.
    The refinement gate depends only on the projected relation
    state; receiver and sender path states enter the message
    function, but not the refinement gate itself.
    
    \item \textbf{Update rank-\(0\) coordinates.}
    When coordinate updates are enabled, the atom-level messages produce
    the geometric increment. \method
    then applies either the position-only update or the
    velocity-conditioned update. Higher-rank paths do not
    carry independent coordinates.

    \item \textbf{Refresh dynamic relation geometry.}
    In future position prediction mode, coordinate-dependent
    same-rank invariant descriptors and their encoded relation
    states are recomputed from
    \(\mathbf R^{(\ell+1)}\) before the next layer. The updated
    path states are retained, while relation instances,
    mediating-path indices, relation subclasses, and semantic
    atom-role tensors remain unchanged. In force field mode,
    coordinates remain fixed and this refresh is omitted.

\end{enumerate}

The layer therefore separates static topological metadata from dynamic
geometry: path membership, relation instances, and semantic roles are
constructed once, whereas only coordinate-dependent invariant quantities
need to be refreshed when atomic positions evolve.

\section{More Experimental Setup Descriptions}
\label{app:experimental_setup}

This section provides the task-specific objectives, data processing,
optimization settings, and evaluation protocols.
Unless otherwise stated, all hyperparameters are selected using the
validation set and then fixed for test evaluation.

\subsection{Data Description}
\label{app:data_detail}

We evaluate \method on four settings covering molecular force field learning, generalization to chemically diverse systems, and direct molecular position prediction. For force field learning, the model predicts the molecular potential energy and the corresponding atomic forces. Energy errors are reported in \(\mathrm{kcal\,mol^{-1}}\), while force errors are reported in \(\mathrm{kcal\,mol^{-1}}\,\text{\AA}^{-1}\). For position prediction, the model directly predicts future atomic coordinates from the current molecular state. The detailed dataset compositions and data splits are described below. Malonaldehyde and malondialdehyde are alternative names for
the same molecular system. For consistency with the main
text, we use \emph{Malondialdehyde} throughout the
supplementary.

\paragraph{MD17 force field prediction.}
MD17~\cite{Chmiela2017} is a molecular-dynamics benchmark containing density-functional-theory trajectories for small organic molecules. We evaluate seven systems: Aspirin, Ethanol, Malondialdehyde, Naphthalene, Salicylic acid, Toluene, and Uracil. Each molecular configuration is associated with a potential energy and per-atom force labels. Following the SO3KRATES~\cite{frank2022so3krates} evaluation protocol, we randomly select \(1{,}000\) configurations for training and \(1{,}000\) configurations for validation for each molecule, while all remaining configurations are used for testing. Table~\ref{tab:md17_dataset_statistics} reports the resulting molecule-specific split sizes. Because the original trajectories differ substantially in length, the MD17 test sets range from \(131{,}770\) configurations for Uracil to \(991{,}237\) configurations for Malondialdehyde.

\begin{table}[!ht]
\centering
\small
\setlength{\tabcolsep}{5.0pt}
\begin{tabular}{lrrrr}
\toprule
Molecule & Total & Train & Validation & Test \\
\midrule
Aspirin          & 211,762 & 1,000 & 1,000 & 209,762 \\
Ethanol          & 555,092 & 1,000 & 1,000 & 553,092 \\
Malondialdehyde    & 993,237 & 1,000 & 1,000 & 991,237 \\
Naphthalene      & 326,250 & 1,000 & 1,000 & 324,250 \\
Salicylic acid   & 320,231 & 1,000 & 1,000 & 318,231 \\
Toluene          & 442,790 & 1,000 & 1,000 & 440,790 \\
Uracil           & 133,770 & 1,000 & 1,000 & 131,770 \\
\bottomrule
\end{tabular}
\caption{Statistics and data splits for MD17 force field prediction. For each molecule, \(1{,}000\) configurations are used for training, \(1{,}000\) for validation, and all remaining configurations for testing.}
\label{tab:md17_dataset_statistics}
\end{table}

\paragraph{Revised MD17 force field prediction.}
The revised MD17 benchmark, rMD17~\cite{Christensen2020}, was introduced to address numerical noise in the energy labels of the original MD17 trajectories. The reference energies and forces were recomputed at the PBE/def2-SVP level of theory using tight self-consistent-field convergence criteria and a dense density-functional-theory integration grid. We evaluate ten molecules: Aspirin, Azobenzene, Benzene, Ethanol, Malondialdehyde, Naphthalene, Paracetamol, Salicylic acid, Toluene, and Uracil. Following the evaluation protocol used by QuinNet~\cite{wang2023quinnet}, we select \(950\) configurations for training, \(50\) for validation, and \(1{,}000\) for testing for each molecular system. 

\paragraph{RNA-Diverse, Non-Capped-Peptides, and Radical-Dipeptides.}
To evaluate generalization beyond conventional small-molecule
trajectories, we additionally consider RNA-Diverse,
Non-Capped-Peptides, and Radical-Dipeptides, following the Grappa~\cite{seute2024grappa} evaluation protocol. RNA-Diverse originates from
the Espaloma benchmark and contains \(64\) RNA trinucleotide systems with
\(3{,}703\) conformations, whose reference quantum-mechanical states were
computed using the B3LYP-D3BJ density functional. Its identity-disjoint
training, validation, and test partitions contain \(52/6/6\) systems and
\(2{,}849/497/357\) conformations, respectively.
Non-Capped-Peptides and Radical-Dipeptides were introduced in the
Grappa-1.3 benchmark to assess force field transfer to less-explored
regions of chemical space. Non-Capped-Peptides contains \(120\) systems
and \(6{,}000\) conformations sampled at \(300\,\mathrm{K}\) and
\(1000\,\mathrm{K}\) using molecular-dynamics simulations driven by
Amber ff99SB-ILDN; its splits contain \(92/18/10\) systems and
\(4{,}600/900/500\) conformations. Radical-Dipeptides contains \(262\)
hydrogen-atom-transfer radical systems and \(2{,}640\) conformations,
formed by removing one hydrogen atom from a peptide; its splits contain
\(208/26/28\) systems and \(2{,}102/266/272\) conformations. Reference
energies and gradients for the latter two datasets were computed using
density-functional theory in Psi4. The benchmark partitions molecular
identities by unique isomeric SMILES, preventing conformations of the
same system from appearing in multiple subsets. Complete split statistics
are reported in Table~\ref{tab:diverse_dataset_statistics}.

\begin{table*}[!ht]
\centering
\small
\setlength{\tabcolsep}{4.5pt}
\begin{tabular}{l|rr|rr|rr|rr}
\toprule
& \multicolumn{2}{c|}{Total}
& \multicolumn{2}{c|}{Train}
& \multicolumn{2}{c|}{Validation}
& \multicolumn{2}{c}{Test} \\
Dataset
& Mol. & Conf.
& Mol. & Conf.
& Mol. & Conf.
& Mol. & Conf. \\
\midrule
RNA-Diverse
& 64  & 3,703
& 52  & 2,849
& 6   & 497
& 6   & 357 \\
Non-Capped-Peptides
& 120 & 6,000
& 92  & 4,600
& 18  & 900
& 10  & 500 \\
Radical-Dipeptides
& 262 & 2,640
& 208 & 2,102
& 26  & 266
& 28  & 272 \\
\bottomrule
\end{tabular}
\caption{Molecule and conformation statistics for the chemically diverse
molecular benchmarks and their identity-disjoint splits.}
\label{tab:diverse_dataset_statistics}
\end{table*}

\paragraph{MD17 future position prediction.}
We also evaluate \method on direct molecular position prediction using the protocol of HEGNN~\cite{cen2024hegnn}. We consider seven MD17 molecules: Aspirin, Ethanol, Malondialdehyde, Naphthalene, Salicylic acid, Toluene, and Uracil. In contrast to force field prediction, the model does not first estimate an energy or force field. Instead, it receives the current atomic coordinates, velocities, and atom types and directly predicts the future atomic positions after a fixed interval, following~\citet{cen2024hegnn}. Each molecular trajectory is transformed into temporally ordered input--target frame pairs. For every molecule, \(500\) frame pairs are used for training, \(2{,}000\) for validation, and \(2{,}000\) for testing, yielding \(4{,}500\) frame pairs per system.

\subsection{Baseline Models}
\label{app:baselines}

We compare \method against representative invariant, equivariant, and higher-order geometric learning models for each task. 

\paragraph{MD17 force field prediction.}
For the original MD17 benchmark, we follow the experimental protocol of SO3KRATES~\cite{frank2022so3krates}, which uses \(1{,}000\) training configurations and \(1{,}000\) validation configurations for each molecule, with the remaining structures used for testing. We compare \method with NequIP~\cite{Batzner2022}, SpookyNet~\cite{Unke2021}, GemNet~\cite{klicpera2021gemnet}, DimeNet~\cite{dimenet}, PaiNN~\cite{schutt2021equivariant}, NewtonNet~\cite{Haghighatlari2022}, and SO3KRATES~\cite{frank2022so3krates}. These baselines cover distance-based invariant models, directional architectures using angular or torsional information, and equivariant models with vector or higher-degree geometric representations. The baseline results are taken from the SO3KRATES comparison under the same \(1\)K-training protocol. 
For \method, the reported results are averaged over three random splits.

\paragraph{rMD17 force field prediction.}
For rMD17, we follow the QuinNet evaluation protocol~\cite{wang2023quinnet}, using \(950\) training configurations, \(50\) validation configurations, and \(1{,}000\) test configurations per molecule. The compared methods are UNiTE~\cite{Qiao2022}, GemNet-T/Q~\cite{klicpera2021gemnet}, NequIP~\cite{Batzner2022}, MACE~\cite{batatia2022mace}, Allegro~\cite{Musaelian2023}, BOTNet~\cite{Batatia2025}, ViSNet~\cite{Wang2024}, and QuinNet~\cite{wang2023quinnet}. This comparison includes both invariant directional models and equivariant interatomic potentials, together with architectures designed to capture higher-body interactions explicitly. All baseline values are taken from the QuinNet and ViSNet papers under their reported rMD17 split and evaluation setting. For \method, the reported results are averaged over five predefined splits.

\paragraph{RNA-Diverse, Non-Capped-Peptides, and Radical-Dipeptides.}
For the chemically diverse systems, we follow the evaluation setting of Grappa~\cite{seute2024grappa}. We compare \method with Grappa, Espaloma~\cite{Takaba2024}, GAFF-2.11~\cite{He2020}, ff14SB~\cite{Maier2015}/RNA.OL3~\cite{Zgarbov2011}, Amber ff99SB-ILDN~\cite{LindorffLarsen2010}, and the mean predictor. These baselines span learned molecular mechanics parameterization methods and conventional transferable force fields. The energy and force errors for RNA-Diverse, Non-Capped-Peptides, and Radical-Dipeptides are taken directly from the corresponding Grappa evaluation tables, which use these datasets to assess transfer to RNA systems, uncapped peptide termini, and radical peptide conformations, respectively. For \method, the reported results are averaged over three runs.

\paragraph{MD17 molecular future position prediction.}
For direct position prediction, we follow the HEGNN protocol~\cite{cen2024hegnn}, which uses \(500\) training, \(2{,}000\) validation, and \(2{,}000\) test frame pairs for each molecule. We compare \method with RF, EGNN~\cite{satorras2021egnn}, EGNNReg, GMN~\cite{huang2022gmn}, Tensor Field Networks (TFN)~\cite{tensorfield}, the SE(3)-Transformer~\cite{fuchs2020se}, and HEGNN~\cite{cen2024hegnn}. For HEGNN, we report variants with maximum representation degree \(l_{\max}\in\{1,2,3,6\}\) in Table~\ref{tab:md17_trajectory_full}, while the main-text table summarizes the best molecule-wise HEGNN result to reduce redundancy. Because this merged result can combine different \(l_{\max}\) values across molecules, it is explicitly labeled as ``HEGNN (best)'' and should not be interpreted as one fixed model configuration. All baseline errors are taken from the HEGNN paper under its reported data split and prediction horizon. For \method, the reported results are averaged over three runs.


\subsection{Energy--Force Prediction}
\label{app:forcefield_setup}

For each molecular configuration with atomic types \(\mathbf Z\),
coordinates \(\mathbf R\), reference energy \(E\), and forces
\(\mathbf F=\{\mathbf F_i\}_{i=1}^{N}\), \method predicts an invariant energy
\(\widehat E_\theta(\mathbf Z,\mathbf R)\). Atomic forces are obtained by
automatic differentiation:
\[
\widehat{\mathbf F}_i
=
-\nabla_{\mathbf r_i}
\widehat E_\theta.
\]
The model is trained with
\begin{equation}
\mathcal L_{\mathrm{EF}}
=
\lambda_E
\left(
\widehat E_\theta-E
\right)^2
+
\frac{\lambda_F}{3N}
\sum_{i=1}^{N}
\left\|
\widehat{\mathbf F}_i-\mathbf F_i
\right\|_2^2,
\label{eq:app_energy_force_loss}
\end{equation}
where \(\lambda_E\) and \(\lambda_F\) control the relative contributions
of the energy and force terms. The factor \(3N\) normalizes the force loss
by the number of Cartesian force components.

The force field experiments use fixed atomic coordinates throughout the
\method backbone. Consequently, path geometry and same-rank geometric
relation features are constructed once per input configuration, while
learned relation states may still be refined across interaction layers.
All force derivatives are computed through the complete energy-prediction
graph; no direct force head is used.


\subsection{Molecular Future Position Prediction}
\label{app:trajectory_setup}

For direct position prediction, each sample consists of the current
atomic state
\[
\left(
\mathbf Z,
\mathbf R^{t},
\mathbf V^{t}
\right)
\]
and target coordinates \(\mathbf R^{t+\Delta}\) after the prediction
interval \(\Delta\). 

\method initializes the path complex from \(\mathbf R^{t}\) and updates only
rank-\(0\) coordinates through its equivariant coordinate mechanism. The
output is the final coordinate state
\[
\widehat{\mathbf R}^{t+\Delta}
=
\mathbf R^{(L)}.
\]
The loss objective is
\begin{equation}
\mathcal L_{\mathrm{traj}}
=
\frac{1}{N}
\sum_{i=1}^{N}
\left\|
\widehat{\mathbf r}_i^{\,t+\Delta}
-
\mathbf r_i^{\,t+\Delta}
\right\|_2^2.
\label{eq:app_trajectory_loss}
\end{equation}
Only the final coordinates are supervised; intermediate
velocity-type outputs are not assigned an auxiliary loss.
After each coordinate update, only coordinate-dependent same-rank invariant descriptors and their
encoded relation states are recomputed from the updated coordinates
before the next interaction layer. The updated path states are
carried forward from the message-passing update and are not
reinitialized from the new coordinates. Path membership,
relation instances, incidence structure, mediating-path
indices, relation subclasses, and semantic atom-role tensors
remain fixed.

\begin{table*}[!ht]
\centering
\small
\setlength{\tabcolsep}{2.2pt}
\begin{tabular}{lcccc}
\toprule
Hyperparameter
& MD17
& rMD17
& Diverse chemistry
& Position prediction \\
\midrule
\multicolumn{5}{l}{\textbf{Optimization}} \\
Optimizer
& AdamW & AdamW & AdamW & AdamW \\
Scheduler
& \multicolumn{4}{c}{Linear warmup followed by reduction on plateau} \\
Learning rate
& \(2.5{\times}10^{-4}\)
& \(2.5{\times}10^{-4}\)
& \(2.5{\times}10^{-4}\)
& \(\{2{\times}10^{-4},\,5{\times}10^{-4},\,10^{-3}\}\) \\
Minimum learning rate
& \(10^{-7}\) & \(10^{-7}\) & \(10^{-7}\) & \(10^{-7}\) \\
Warmup steps
& 1,000 & 1,000 & 1,000 & 1,000 \\
Gradient-clipping norm
& 100 & 100 & 100 & 100 \\
Batch size
& 4 & 4 & 4 & 100 \\
Maximum epochs
& 3,000 & 3,000 & 1,000 & 1,000 \\
Weight decay
& 0 & 0 & 0 & 0 \\
Early-stopping patience
& 600 & 600 & 600 & 300 \\
\midrule
\multicolumn{5}{l}{\textbf{Architecture}} \\
Message-passing layers \(L\)
& 8 & 8 & 4 & \(\{4,5\}\) \\
Rank-wise path dimensions
\((d_0,d_1,d_2,d_3)\)
& \((192,192,128,64)\)
& \((192,192,128,64)\)
& \((192,192,128,64)\)
& \((192,192,128,64)\) \\
Relation dimension \(d_e\)
& 48 & 48 & 48 & 48 \\
Cutoff radius \(r_{\mathrm{cut}}\) (\AA)
& 5.0 & 5.0 & 5.0 & 8.0 \\
Number of radial basis functions
& 32 & 32 & 32 & 32 \\
Circular Chebyshev order \(K\)
& 7 & 7 & 7 & 7 \\
Relation-state refinement
& Yes & Yes & Yes & No \\
Coordinate updates
& No & No & No & Yes \\
Velocity conditioning
& No & No & No & Yes \\
\midrule
\multicolumn{5}{l}{\textbf{Training objective}} \\
Energy loss
& MSE & MSE & MSE & -- \\
Force loss
& MSE & MSE & MSE & -- \\
Energy-loss weight \(\lambda_E\)
& 0.05 & 0.01 & 0.01 & -- \\
Force-loss weight \(\lambda_F\)
& 0.95 & 0.99 & 0.99 & -- \\
Position loss
& -- & -- & -- & MSE \\
\bottomrule
\end{tabular}
\caption{Hyperparameters of \method across the four experimental settings.
Diverse chemistry comprises RNA-Diverse, Non-Capped-Peptides, and
Radical-Dipeptides. Braced entries denote values selected separately for
individual datasets or configurations.}
\label{tab:training_hyperparameters}
\end{table*}

\subsection{Model Configuration}
\label{app:model_training_setup}

The hyperparameter settings used for each experimental regime are summarized in
Table~\ref{tab:training_hyperparameters}. Unless otherwise stated, MD17,
rMD17, and the chemically diverse benchmarks share the same architecture family and optimizer, while molecular future position
prediction uses coordinate updates, velocity inputs, a larger cutoff, and
task-specific choices of learning rate and depth. All experiments are run
on NVIDIA A40 GPUs with $46$\,GB memory.

\subsection{Computational Analysis}
\label{app:efficiency_measurements}

Path lifting and all coordinate-independent topological metadata are
precomputed before training. Covalent bonds are identified using
OpenBabel, and the cached data include rank-wise path-to-atom mappings,
batch assignments, incidence and adjacency indices, mediating face or
coface indices, proper/improper and counter-/co-oriented five-body labels,
and canonical semantic atom roles. We evaluate computational efficiency
on the Aspirin system for both rMD17 force field prediction and MD17 future position prediction, reporting parameter count, peak
accelerator memory, one-time preprocessing cost, training time per epoch,
and inference time per sample. For future position
prediction, we additionally quantify the overhead of recomputing
coordinate-dependent geometry after each coordinate update.

\begin{table*}[!ht]
\centering
\small
\setlength{\tabcolsep}{4.5pt}
\begin{tabular}{lcc}
\toprule
Efficiency metric
& rMD17 force field prediction
& MD17 future position prediction \\
\midrule
\multicolumn{3}{l}{\textbf{Model and runtime cost}} \\
Parameter count
& 12.3M & 5.9M / 7.3M \\
Peak accelerator memory
& 3.8\,GB & 4.7\,GB \\
One-time preprocessing time
& 26\,s & 30\,s \\
Training time per epoch
& 120\,s & 4\,s \\
Inference time per sample
& 0.040\,s & 0.0025\,s \\
\midrule
\multicolumn{3}{l}{\textbf{Precomputation and dynamic geometry}} \\
Path lifting and topology cached
& Yes & Yes \\
Coordinate-dependent geometry recomputed
& No & Yes \\
Geometry-recomputation time per epoch
& -- & 0.23\,s \\
Fraction of training time
& -- & 5.75\% \\
\bottomrule
\end{tabular}
\caption{
Computational analysis of \method on Aspirin for rMD17
force field prediction and MD17 future position prediction.
Path lifting and all coordinate-independent metadata are cached once
before training. Runtime measurements exclude data loading and one-time
preprocessing unless stated otherwise. For future position prediction,
coordinate-dependent relation geometry is recomputed after each
coordinate update. The parameter counts \(5.9\)M and \(7.3\)M correspond to
\(L=4\) and \(L=5\), respectively.
}
\label{tab:computational_efficiency}
\end{table*}

\begin{table*}[!ht]
\centering
\fontsize{9}{10}\selectfont
\setlength{\tabcolsep}{1.5pt}
\begin{tabular}{lcccccccccc}
\toprule
Molecule
& Target
& UNiTE
& \makecell{GemNet\\(T/Q)}
& NequIP
& MACE
& Allegro
& BOTNet
& ViSNet
& QuinNet
& \method \\
\midrule

\multirow{2}{*}{Aspirin}
& E
& 0.0550
& --
& 0.0530
& 0.0507
& 0.0530
& 0.0530
& \textbf{0.0445}
& \underline{0.0486}
& 0.0718$\pm$0.0293 \\
& F
& 0.1750
& 0.2191
& 0.1891
& 0.1522
& 0.1683
& 0.1960
& \underline{0.1520}
& \textbf{0.1429}
& 0.2075$\pm$0.0179 \\
\midrule

\multirow{2}{*}{Azobenzene}
& E
& 0.0250
& --
& \underline{0.0161}
& 0.0277
& 0.0277
& \underline{0.0161}
& \textbf{0.0156}
& 0.0394
& 0.0464$\pm$0.0007 \\
& F
& 0.0970
& --
& 0.0669
& 0.0692
& 0.0600
& 0.0761
& \underline{0.0585}
& \textbf{0.0513}
& 0.1327$\pm$0.0058 \\
\midrule

\multirow{2}{*}{Benzene}
& E
& 0.0020
& --
& \underline{0.0009}
& 0.0092
& 0.0069
& \textbf{0.0007}
& \textbf{0.0007}
& 0.0096
& 0.0012$\pm$0.0006 \\
& F
& 0.0170
& 0.0115
& 0.0069
& 0.0069
& \textbf{0.0046}
& 0.0069
& 0.0056
& \underline{0.0047}
& 0.0099$\pm$0.0007 \\
\midrule

\multirow{2}{*}{Ethanol}
& E
& 0.0140
& --
& \underline{0.0092}
& \underline{0.0092}
& \underline{0.0092}
& \underline{0.0092}
& \textbf{0.0078}
& 0.0096
& 0.0112$\pm$0.0069 \\
& F
& 0.0850
& 0.0830
& 0.0646
& \textbf{0.0484}
& \textbf{0.0484}
& 0.0738
& 0.0522
& \underline{0.0516}
& 0.0646$\pm$0.0015 \\
\midrule

\multirow{2}{*}{Malondialdehyde}
& E
& 0.0250
& --
& 0.0184
& 0.0184
& \underline{0.0138}
& 0.0184
& \textbf{0.0132}
& 0.0168
& 0.0173$\pm$0.0008 \\
& F
& 0.1520
& 0.1522
& 0.1176
& 0.0945
& \textbf{0.0830}
& 0.1338
& 0.0893
& \underline{0.0875}
& 0.1129$\pm$0.0045 \\
\midrule

\multirow{2}{*}{Naphthalene}
& E
& 0.0110
& --
& \textbf{0.0046}
& 0.0115
& \textbf{0.0046}
& \textbf{0.0046}
& \underline{0.0057}
& 0.0174
& 0.0089$\pm$0.0014 \\
& F
& 0.0600
& 0.0438
& 0.0300
& 0.0369
& \textbf{0.0208}
& 0.0415
& 0.0291
& \underline{0.0242}
& 0.0415$\pm$0.0053 \\
\midrule

\multirow{2}{*}{Paracetamol}
& E
& 0.0440
& --
& 0.0323
& \underline{0.0300}
& 0.0346
& \underline{0.0300}
& \textbf{0.0258}
& 0.0362
& 0.0467$\pm$0.0035 \\
& F
& 0.1640
& --
& 0.1361
& 0.1107
& 0.1130
& 0.1338
& \underline{0.1029}
& \textbf{0.0979}
& 0.1530$\pm$0.0055 \\
\midrule

\multirow{2}{*}{Salicylic acid}
& E
& \underline{0.0170}
& --
& \textbf{0.0161}
& 0.0208
& 0.0208
& 0.0184
& \textbf{0.0161}
& 0.0330
& 0.0361$\pm$0.0034 \\
& F
& 0.0880
& 0.1222
& 0.0922
& \underline{0.0715}
& \textbf{0.0669}
& 0.0992
& 0.0795
& 0.0771
& 0.1277$\pm$0.0052 \\
\midrule

\multirow{2}{*}{Toluene}
& E
& 0.0100
& --
& \underline{0.0069}
& 0.0115
& 0.0092
& \underline{0.0069}
& \textbf{0.0059}
& 0.0139
& 0.0087$\pm$0.0003 \\
& F
& 0.0580
& 0.0507
& 0.0369
& 0.0346
& 0.0415
& 0.0438
& \underline{0.0264}
& \textbf{0.0244}
& 0.0480$\pm$0.0010 \\
\midrule

\multirow{2}{*}{Uracil}
& E
& 0.0130
& --
& \underline{0.0092}
& 0.0115
& 0.0138
& \underline{0.0092}
& \textbf{0.0069}
& 0.0149
& 0.0127$\pm$0.0011 \\
& F
& 0.0880
& 0.0876
& 0.0669
& \underline{0.0484}
& \textbf{0.0415}
& 0.0738
& 0.0495
& 0.0487
& 0.0816$\pm$0.0065 \\
\bottomrule
\end{tabular}
\caption{MAEs for energy
(\(\mathrm{kcal\,mol^{-1}}\)) and forces
(\(\mathrm{kcal\,mol^{-1}\,\text{\AA}^{-1}}\)) on rMD17 with
\(950\) training samples. Best and second-best results are bolded and
underlined, respectively.}
\label{tab:rmd17_results_full}
\end{table*}

\begin{table*}[!ht]
\centering
\fontsize{9}{10}\selectfont
\setlength{\tabcolsep}{1.5pt} 
\begin{tabular}{lcccccccc}
\toprule
Dataset
& Metric
& \method
& Grappa
& Espaloma
& GAFF-2.11
& ff14SB,RNA.OL3
& ff99SB-ILDN
& Mean Predictor \\
\midrule
\multirow{2}{*}{Radical-Dipeptides}
& E
& $\mathbf{1.9} \pm \mathbf{0.1}$
& \underline{3.3}
& --
& --
& --
& --
& 8.7 \\
& F
& $\mathbf{1.2} \pm \mathbf{0.0}$
& \underline{6.8}
& --
& --
& --
& --
& 41.3 \\
\midrule
\multirow{2}{*}{Non-Capped-Peptides}
& E
& $\mathbf{2.1} \pm \mathbf{0.1}$
& \underline{2.2}
& --
& 4.2
& --
& 4.0
& 7.2 \\
& F
& $\mathbf{0.8} \pm \mathbf{0.1}$
& \underline{6.1}
& --
& 12.1
& --
& 12.6
& 45.8 \\
\midrule
\multirow{2}{*}{RNA-Diverse}
& E
& $\mathbf{1.1} \pm \mathbf{0.0}$
& \underline{3.3}
& 4.2
& 6.5
& 6.0
& --
& 5.4 \\
& F
& $\mathbf{0.5} \pm \mathbf{0.1}$
& \underline{3.7}
& 4.4
& 16.7
& 19.4
& --
& 17.1 \\
\bottomrule
\end{tabular}
\caption{
RMSE for energy ($\mathrm{kcal\,mol^{-1}}$) and forces ($\mathrm{kcal\,mol^{-1}}\,\text{\AA}^{-1}$) on RNA-Diverse, Non-Capped-Peptides, and Radical-Dipeptides datasets. The best and the second-best results are bolded and underlined, respectively.}
\label{tab:complex_force_field_results_full}
\end{table*}

\begin{table*}[!ht]
\centering
\fontsize{9}{10}\selectfont
\setlength{\tabcolsep}{2.4pt}
\begin{tabular}{lccccccc}
\toprule
Model
& Aspirin
& Ethanol
& {Malondialdehyde}
& {Naphthalene}
& Salicylic
& Toluene
& Uracil \\
\midrule
RF
& $10.94{\pm}0.01$
& $4.64{\pm}0.01$
& $13.93{\pm}0.03$
& $0.50{\pm}0.01$
& $1.23{\pm}0.01$
& $10.93{\pm}0.04$
& $0.64{\pm}0.01$ \\

EGNN
& $14.41{\pm}0.15$
& $4.64{\pm}0.01$
& $13.64{\pm}0.01$
& $0.47{\pm}0.02$
& $1.02{\pm}0.02$
& $11.78{\pm}0.07$
& $0.64{\pm}0.01$ \\

EGNNReg
& $13.82{\pm}0.19$
& $6.06{\pm}0.01$
& $13.49{\pm}0.06$
& $0.63{\pm}0.01$
& $1.68{\pm}0.01$
& $11.05{\pm}0.01$
& $0.66{\pm}0.01$ \\

GMN
& $10.14{\pm}0.03$
& $4.83{\pm}0.01$
& $13.11{\pm}0.03$
& $0.40{\pm}0.01$
& $0.91{\pm}0.01$
& $\mathbf{10.22{\pm}0.08}$
& $0.59{\pm}0.01$ \\

TFN ($l_{\max}{=}2$)
& $12.37{\pm}0.18$
& $4.81{\pm}0.04$
& $13.62{\pm}0.08$
& $0.49{\pm}0.01$
& $1.03{\pm}0.02$
& $10.89{\pm}0.01$
& $0.84{\pm}0.02$ \\

SE(3)-Tr. ($l_{\max}{=}2$)
& $11.12{\pm}0.06$
& $4.74{\pm}0.13$
& $13.89{\pm}0.02$
& $0.52{\pm}0.01$
& $1.13{\pm}0.02$
& $10.88{\pm}0.06$
& $0.79{\pm}0.02$ \\
\midrule

HEGNN ($l_{\max}{=}1$)
& $10.32{\pm}0.58$
& $\underline{4.63{\pm}0.01}$
& $\underline{12.85{\pm}0.01}$
& $\underline{0.38{\pm}0.01}$
& $0.90{\pm}0.05$
& $10.56{\pm}0.10$
& $0.56{\pm}0.02$ \\

HEGNN ($l_{\max}{=}2$)
& $10.04{\pm}0.45$
& $\underline{4.63{\pm}0.01}$
& $\underline{12.85{\pm}0.01}$
& $0.39{\pm}0.01$
& $0.91{\pm}0.06$
& $10.56{\pm}0.05$
& $0.55{\pm}0.01$ \\

HEGNN ($l_{\max}{=}3$)
& $10.20{\pm}0.23$
& $\underline{4.63{\pm}0.01}$
& $\underline{12.85{\pm}0.02}$
& $\mathbf{0.37{\pm}0.01}$
& $0.94{\pm}0.10$
& $\underline{10.55{\pm}0.16}$
& $\mathbf{0.52{\pm}0.01}$ \\

HEGNN ($l_{\max}{=}6$)
& $\underline{9.94{\pm}0.07}$
& $\mathbf{4.62{\pm}0.01}$
& $\underline{12.85{\pm}0.01}$
& $\mathbf{0.37{\pm}0.02}$
& $\underline{0.88{\pm}0.02}$
& $10.56{\pm}0.33$
& $0.54{\pm}0.01$ \\
\midrule

\method
& $\mathbf{9.64{\pm}0.16}$
& $\mathbf{4.62{\pm}0.00}$
& $\mathbf{12.81{\pm}0.01}$
& $\underline{0.38{\pm}0.01}$
& $\mathbf{0.84{\pm}0.02}$
& $10.82{\pm}0.07$
& $\underline{0.53{\pm}0.01}$ \\
\bottomrule
\end{tabular}
\caption{MSE ($\times 10^{-2}$) on MD17, including all HEGNN configurations with \(l_{\max}\in\{1,2,3,6\}\). Results are reported as mean error \(\pm\) standard deviation over repeated runs, with lower values indicating better performance. Best and second-best results are bolded and underlined, respectively.}
\label{tab:md17_trajectory_full}
\end{table*}

\section{More Experimental Results}
\label{app:more_experiment}

Complete results for rMD17 force field prediction, the RNA-Diverse,
Non-Capped-Peptides, and Radical-Dipeptides benchmarks, and MD17
future position prediction are reported in Tables~\ref{tab:rmd17_results_full},
\ref{tab:complex_force_field_results_full}, and~\ref{tab:md17_trajectory_full}, respectively.

\subsection{Effect of Triangle-Complete Rank-\(2\) Support}
\label{app:triangle_complete_ablation}

We isolate the effect of triangle-complete rank-\(2\) support by
replacing
\(\mathcal F_1^\triangle(\upsilon)\) with the canonical boundary
\(\mathcal B(\upsilon)\) in
\(\operatorname{adj}_{1,1,2}\),
\(\operatorname{inc}_{1,2}\), and
\(\operatorname{inc}_{2,1}\), while leaving the lifted path sets,
all remaining relation types, model dimensions, optimization settings,
data splits, and random seeds unchanged. The canonical variant therefore
communicates with only the two consecutive pair paths
\((i,j)\) and \((j,k)\), whereas the triangle-complete variant
additionally exposes \((i,k)\) whenever that pair is already present in
\(\mathcal P_1\).

\begin{table}[!ht]
\centering
\small
\begin{tabular}{lccc}
\toprule
Molecule & Rank-\(2\) support & Energy \(\downarrow\)
& Force \(\downarrow\) \\
\midrule
Aspirin
&
Canonical boundary
&
\textnormal{0.0837}
&
\textnormal{0.2237}
\\
&
Triangle-complete
&
\textbf{0.0718}
&
\textbf{0.2075}
\\
\midrule
Benzene
&
Canonical boundary
&
\textnormal{0.0050}
&
\textnormal{0.0107}
\\
&
Triangle-complete
&
\textbf{0.0012}
&
\textbf{0.0099}
\\
\bottomrule
\end{tabular}
\caption{
Effect of triangle-complete rank-\(2\) support on rMD17 Aspirin and
Benzene. Energy and force MAEs are reported in
\(\mathrm{kcal\,mol^{-1}}\) and
($\mathrm{kcal\,mol^{-1}}\,\text{\AA}^{-1}$), respectively. The two variants
differ only in whether an already existing endpoint pair participates
in rank-\(2\)-mediated same- and cross-rank communication.
}
\label{tab:triangle_complete_ablation}
\end{table}

Table~\ref{tab:triangle_complete_ablation} shows that
triangle-complete rank-\(2\) support reduces both energy and force MAE
on Aspirin and Benzene. For Aspirin, the energy and force errors
decrease from \(0.0837\) and \(0.2237\) to \(0.0718\) and \(0.2075\),
respectively; for Benzene, they decrease from \(0.0050\) and \(0.0107\)
to \(0.0012\) and \(0.0099\). These improvements are obtained without
adding new pair paths, changing the cutoff, or increasing the primitive
interaction order. The results therefore support the proposed
communication design: when an angle path's atoms already form a
triangle in the local pair graph, exposing all three existing pair
states to direct rank-\(2\)-mediated communication can improve the
representation of the three-atom motif.

\section{Limitations}
\label{sec:limitations}

\method explicitly models molecular many-body structure, but several
limitations remain. First, the current path lifting is restricted to rank
\(3\). Extending the hierarchy could capture richer interaction patterns,
but would increase preprocessing, memory, and message-passing costs.
Second, the relation inventory and geometric descriptors are motivated by classical force field formulation and may not fully represent reactive
regimes involving bond breaking or formation. 
Third, explicit path and relation construction incurs additional
preprocessing and memory overhead compared with atom-only architectures. Finally, our evaluation focuses on
energy, force, and future position prediction; assessing scalability
and generalization on larger biomolecular systems remains an important
direction for future work.

\section{Broader Impact}
\label{sec:broader_impact}

Accurate and efficient molecular force fields can accelerate molecular
simulation and support applications in materials discovery, chemical
design, and computational biology. By explicitly encoding physically
meaningful many-body interactions, \method may improve the reliability and
interpretability of learned interatomic models while reducing dependence on
expensive quantum-mechanical calculations. These benefits could lower the
computational cost of exploring molecular systems and enable wider use of
high-fidelity simulation.

At the same time, the model inherits the limitations and biases of its
training data and should not be treated as a substitute for experimental or
high-level quantum-mechanical validation. Predictions may be unreliable for
chemical compositions, charge states, conformations, or reaction regimes
that are poorly represented during training. Errors in learned force fields
can also accumulate in downstream simulations. Therefore, applications in
safety-critical domains, including drug development and hazardous-material
design, require uncertainty assessment, domain-specific validation, and
appropriate expert oversight. More broadly, improved molecular modeling may
be used for both beneficial and harmful chemical design; responsible use,
access control where appropriate, and transparent reporting of model
coverage and failure modes are therefore important.

\bibliography{aaai2027}

@inproceedings{
    battiloro2025etnn,
    title={E(n) Equivariant Topological Neural Networks},
    author={Claudio Battiloro and Ege Karaismailoglu and Mauricio Tec and George Dasoulas and Michelle Audirac and Francesca Dominici},
    booktitle={The Thirteenth International Conference on Learning Representations},
    year={2025},
}

@inproceedings{
    li2024pcnn,
    title={Path Complex Neural Network for Molecular Property Prediction},
    author={Longlong Li and Xiang Liu and Guanghui Wang and Yu Guang Wang and Kelin Xia},
    booktitle={ICML 2024 Workshop on Geometry-grounded Representation Learning and Generative Modeling},
    year={2024},
}

@inproceedings{truong2024paths,
  title={Weisfeiler and Lehman Go Paths: Learning Topological Features via Path Complexes},
  author={Truong, Quang and Chin, Peter},
  booktitle={Proceedings of the AAAI Conference on Artificial Intelligence},
  volume={38},
  pages={15382--15391},
  year={2024}
}

@inproceedings{batatia2022mace,
  series = {NeurIPS 2022},
  title = {MACE: Higher Order Equivariant Message Passing Neural Networks for Fast and Accurate Force Fields},
  booktitle = {Advances in Neural Information Processing Systems 35},
  publisher = {Neural Information Processing Systems Foundation,  Inc. (NeurIPS)},
  author = {Batatia,  Ilyes and Kovacs,  David P and Simm,  Gregor and Ortner,  Christoph and Csanyi,  Gabor},
  year = {2022},
  pages = {11423–11436},
  collection = {NeurIPS 2022}
}

@inproceedings{
    wang2023quinnet,
    title={Efficiently incorporating quintuple interactions into geometric deep learning force fields},
    author={Zun Wang and Guoqing Liu and Yichi Zhou and Tong Wang and Bin Shao},
    booktitle={Thirty-seventh Conference on Neural Information Processing Systems},
    year={2023},
}

@inproceedings{cen2024hegnn,
  title={Are High-Degree Representations Really Unnecessary in Equivariant Graph Neural Networks?},
  author={Cen, Jiacheng and Li, Anyi and Lin, Ning and Ren, Yuxiang and Wang, Zihe and Huang, Wenbing},
  booktitle={The Thirty-eighth Annual Conference on Neural Information Processing Systems},
  year={2024},
}

@inproceedings{satorras2021egnn,
  author = {Satorras,  Victor Garcia and Hoogeboom,  Emiel and Welling,  Max},
  title = {E(n) Equivariant Graph Neural Networks},
  year = {2021},
  booktitle = {International Conference on Machine Learning},
}

@article{pathcomplex,
  title={Homologies of path complexes and digraphs},
  author={Grigor'yan, Alexander and Lin, Yong and Muranov, Yuri and Yau, Shing-Tung},
  journal={arXiv preprint arXiv:1207.2834},
  year={2012}
}

@inproceedings{gasteiger_dimenet_2020,
  title = {Directional Message Passing for Molecular Graphs},
  author = {Gasteiger, Johannes and Gro{\ss}, Janek and G{\"u}nnemann, Stephan},
  booktitle={International Conference on Learning Representations (ICLR)},
  year = {2020}
}

@inproceedings{gasteiger_dimenetpp_2020,
    title = {Fast and Uncertainty-Aware Directional Message Passing for Non-Equilibrium Molecules},
    author = {Gasteiger, Johannes and Giri, Shankari and Margraf, Johannes T. and G{\"u}nnemann, Stephan},
    booktitle={Machine Learning for Molecules Workshop, NeurIPS},
    year = {2020} 
}

@article{schutt2017schnet,
  title={{SchNet}: A continuous-filter convolutional neural network for modeling quantum interactions},
  author={Sch{\"u}tt, Kristof and Kindermans, Pieter-Jan and Sauceda Felix, Huziel Enoc and Chmiela, Stefan and Tkatchenko, Alexandre and M{\"u}ller, Klaus-Robert},
  journal={Advances in Neural Information Processing Systems},
  volume={30},
  year={2017}
}

@inproceedings{
    liu2022spherical,
    title={Spherical Message Passing for 3D Molecular Graphs},
    author={Yi Liu and Limei Wang and Meng Liu and Yuchao Lin and Xuan Zhang and Bora Oztekin and Shuiwang Ji},
    booktitle={International Conference on Learning Representations},
    year={2022},
}

@inproceedings{
    klicpera2021gemnet,
    title={GemNet: Universal Directional Graph Neural Networks for Molecules},
    author={Johannes Klicpera and Florian Becker and Stephan G{\"u}nnemann},
    booktitle={Advances in Neural Information Processing Systems},
    editor={A. Beygelzimer and Y. Dauphin and P. Liang and J. Wortman Vaughan},
    year={2021},
}

@inproceedings{schutt2021equivariant,
  title={Equivariant message passing for the prediction of tensorial properties and molecular spectra},
  author={Sch{\"u}tt, Kristof and Unke, Oliver and Gastegger, Michael},
  booktitle={International Conference on Machine Learning},
  pages={9377--9388},
  year={2021},
  organization={PMLR}
}

@article{Wang2024,
  title = {Enhancing geometric representations for molecules with equivariant vector-scalar interactive message passing},
  volume = {15},
  ISSN = {2041-1723},
  number = {1},
  journal = {Nature Communications},
  publisher = {Springer Science and Business Media LLC},
  author = {Wang,  Yusong and Wang,  Tong and Li,  Shaoning and He,  Xinheng and Li,  Mingyu and Wang,  Zun and Zheng,  Nanning and Shao,  Bin and Liu,  Tie-Yan},
  year = {2024},
  month = Jan 
}

@article{frank2022so3krates,
  title={So3krates: Equivariant attention for interactions on arbitrary length-scales in molecular systems},
  author={Frank, Thorben and Unke, Oliver and M{\"u}ller, Klaus-Robert},
  journal={Advances in Neural Information Processing Systems},
  volume={35},
  pages={29400--29413},
  year={2022}
}

@inproceedings{aykent2025gotennet,
  author = {Aykent, Sarp and Xia, Tian},
  booktitle = {The Thirteenth International Conference on Learning Representations},
  year = {2025},
  title = {{GotenNet: Rethinking Efficient 3D Equivariant Graph Neural Networks}},
}

@inproceedings{
    huang2022gmn,
    title={Equivariant Graph Mechanics Networks with Constraints},
    author={Wenbing Huang and Jiaqi Han and Yu Rong and Tingyang Xu and Fuchun Sun and Junzhou Huang},
    booktitle={International Conference on Learning Representations},
    year={2022},
}

@inproceedings{bodnarMPSN,
  title = 	 {Weisfeiler and {Lehman} Go Topological: Message Passing Simplicial Networks},
  author =       {Bodnar, Cristian and Frasca, Fabrizio and Wang, Yuguang and Otter, Nina and Montufar, Guido F and Li{\'o}, Pietro and Bronstein, Michael},
  booktitle = 	 {Proceedings of the 38th International Conference on Machine Learning},
  pages = 	 {1026--1037},
  year = 	 {2021},
  editor = 	 {Meila, Marina and Zhang, Tong},
  volume = 	 {139},
  series = 	 {Proceedings of Machine Learning Research},
  month = 	 {Jul},
  publisher =    {PMLR},
}

@InProceedings{eijkelboom23a,
  title = 	 {E$(n)$ Equivariant Message Passing Simplicial Networks},
  author =       {Eijkelboom, Floor and Hesselink, Rob and Bekkers, Erik J},
  booktitle = 	 {Proceedings of the 40th International Conference on Machine Learning},
  pages = 	 {9071--9081},
  year = 	 {2023},
  editor = 	 {Krause, Andreas and Brunskill, Emma and Cho, Kyunghyun and Engelhardt, Barbara and Sabato, Sivan and Scarlett, Jonathan},
  volume = 	 {202},
  series = 	 {Proceedings of Machine Learning Research},
  month = 	 {23--29 Jul},
  publisher =    {PMLR},
}

@InProceedings{kovac-24a,
  title = 	 {E(n) Equivariant Message Passing Cellular Networks},
  author =       {Kova\u{c}, Veljko and Bekkers, Erik and Li\'{o}, Pietro and Eijkelboom, Floor},
  booktitle = 	 {Proceedings of the Geometry-grounded Representation Learning and Generative Modeling Workshop (GRaM)},
  pages = 	 {173--186},
  year = 	 {2024},
  editor = 	 {Vadgama, Sharvaree and Bekkers, Erik and Pouplin, Alison and Kaba, Sekou-Oumar and Walters, Robin and Lawrence, Hannah and Emerson, Tegan and Kvinge, Henry and Tomczak, Jakub and Jegelka, Stephanie},
  volume = 	 {251},
  series = 	 {Proceedings of Machine Learning Research},
  month = 	 {29 Jul},
  publisher =    {PMLR},
}

@inproceedings{
    seute2024grappa,
    title={Grappa - A Machine Learned Molecular Mechanics Force Field},
    author={Leif Seute and Eric Hartmann and Jan Stuehmer and Frauke Gr{\"a}ter},
    booktitle={ICML 2024 AI for Science Workshop},
    year={2024},
}

@article{Chmiela2017,
  title = {Machine learning of accurate energy-conserving molecular force fields},
  volume = {3},
  ISSN = {2375-2548},
  number = {5},
  journal = {Science Advances},
  publisher = {American Association for the Advancement of Science (AAAS)},
  author = {Chmiela,  Stefan and Tkatchenko,  Alexandre and Sauceda,  Huziel E. and Poltavsky,  Igor and Sch\"{u}tt,  Kristof T. and M\"{u}ller,  Klaus-Robert},
  year = {2017},
  month = May 
}

@article{Christensen2020,
  title = {On the role of gradients for machine learning of molecular energies and forces},
  volume = {1},
  ISSN = {2632-2153},
  number = {4},
  journal = {Machine Learning: Science and Technology},
  publisher = {IOP Publishing},
  author = {Christensen,  Anders S and von Lilienfeld,  O Anatole},
  year = {2020},
  month = Oct,
  pages = {045018}
}

@article{Takaba2024,
  title = {Machine-learned molecular mechanics force fields from large-scale quantum chemical data},
  volume = {15},
  ISSN = {2041-6539},
  number = {32},
  journal = {Chemical Science},
  publisher = {Royal Society of Chemistry (RSC)},
  author = {Takaba,  Kenichiro and Friedman,  Anika J. and Cavender,  Chapin E. and Behara,  Pavan Kumar and Pulido,  Iván and Henry,  Michael M. and MacDermott-Opeskin,  Hugo and Iacovella,  Christopher R. and Nagle,  Arnav M. and Payne,  Alexander Matthew and Shirts,  Michael R. and Mobley,  David L. and Chodera,  John D. and Wang,  Yuanqing},
  year = {2024},
  pages = {12861–12878}
}

@article{Batzner2022,
  title = {E(3)-equivariant graph neural networks for data-efficient and accurate interatomic potentials},
  volume = {13},
  ISSN = {2041-1723},
  number = {1},
  journal = {Nature Communications},
  publisher = {Springer Science and Business Media LLC},
  author = {Batzner,  Simon and Musaelian,  Albert and Sun,  Lixin and Geiger,  Mario and Mailoa,  Jonathan P. and Kornbluth,  Mordechai and Molinari,  Nicola and Smidt,  Tess E. and Kozinsky,  Boris},
  year = {2022},
  month = May 
}

@article{Unke2021,
  title = {SpookyNet: Learning force fields with electronic degrees of freedom and nonlocal effects},
  volume = {12},
  ISSN = {2041-1723},
  number = {1},
  journal = {Nature Communications},
  publisher = {Springer Science and Business Media LLC},
  author = {Unke,  Oliver T. and Chmiela,  Stefan and Gastegger,  Michael and Sch\"{u}tt,  Kristof T. and Sauceda,  Huziel E. and M\"{u}ller,  Klaus-Robert},
  year = {2021},
  month = Dec 
}

@inproceedings{dimenet,
 author = {Gasteiger, Johannes and Yeshwanth, Chandan and G\"{u}nnemann, Stephan},
 booktitle = {Advances in Neural Information Processing Systems},
 editor = {M. Ranzato and A. Beygelzimer and Y. Dauphin and P.S. Liang and J. Wortman Vaughan},
 pages = {15421--15433},
 publisher = {Curran Associates, Inc.},
 title = {Directional Message Passing on Molecular Graphs via Synthetic Coordinates},
 volume = {34},
 year = {2021}
}

@article{Haghighatlari2022,
  title = {NewtonNet: a Newtonian message passing network for deep learning of interatomic potentials and forces},
  volume = {1},
  ISSN = {2635-098X},
  number = {3},
  journal = {Digital Discovery},
  publisher = {Royal Society of Chemistry (RSC)},
  author = {Haghighatlari,  Mojtaba and Li,  Jie and Guan,  Xingyi and Zhang,  Oufan and Das,  Akshaya and Stein,  Christopher J. and Heidar-Zadeh,  Farnaz and Liu,  Meili and Head-Gordon,  Martin and Bertels,  Luke and Hao,  Hongxia and Leven,  Itai and Head-Gordon,  Teresa},
  year = {2022},
  pages = {333–343}
}

@article{Qiao2022,
  title = {Informing geometric deep learning with electronic interactions to accelerate quantum chemistry},
  volume = {119},
  ISSN = {1091-6490},
  number = {31},
  journal = {Proceedings of the National Academy of Sciences},
  publisher = {National Academy of Sciences},
  author = {Qiao,  Zhuoran and Christensen,  Anders S. and Welborn,  Matthew and Manby,  Frederick R. and Anandkumar,  Anima and Miller,  Thomas F.},
  year = {2022},
  month = Jul
}

@article{Musaelian2023,
  title = {Learning local equivariant representations for large-scale atomistic dynamics},
  volume = {14},
  ISSN = {2041-1723},
  number = {1},
  journal = {Nature Communications},
  publisher = {Springer Science and Business Media LLC},
  author = {Musaelian,  Albert and Batzner,  Simon and Johansson,  Anders and Sun,  Lixin and Owen,  Cameron J. and Kornbluth,  Mordechai and Kozinsky,  Boris},
  year = {2023},
  month = Feb 
}

@article{Batatia2025,
  title = {The design space of E(3)-equivariant atom-centred interatomic potentials},
  volume = {7},
  ISSN = {2522-5839},
  number = {1},
  journal = {Nature Machine Intelligence},
  publisher = {Springer Science and Business Media LLC},
  author = {Batatia,  Ilyes and Batzner,  Simon and Kovács,  Dávid Péter and Musaelian,  Albert and Simm,  Gregor N. C. and Drautz,  Ralf and Ortner,  Christoph and Kozinsky,  Boris and Csányi,  Gábor},
  year = {2025},
  month = Jan,
  pages = {56–67}
}

@article{He2020,
  title = {A fast and high-quality charge model for the next generation general AMBER force field},
  volume = {153},
  ISSN = {1089-7690},
  number = {11},
  journal = {The Journal of Chemical Physics},
  publisher = {AIP Publishing},
  author = {He,  Xibing and Man,  Viet H. and Yang,  Wei and Lee,  Tai-Sung and Wang,  Junmei},
  year = {2020},
  month = Sep
}

@article{Maier2015,
  title = {ff14SB: Improving the Accuracy of Protein Side Chain and Backbone Parameters from ff99SB},
  volume = {11},
  ISSN = {1549-9626},
  number = {8},
  journal = {Journal of Chemical Theory and Computation},
  publisher = {American Chemical Society (ACS)},
  author = {Maier,  James A. and Martinez,  Carmenza and Kasavajhala,  Koushik and Wickstrom,  Lauren and Hauser,  Kevin E. and Simmerling,  Carlos},
  year = {2015},
  month = Jul,
  pages = {3696–3713}
}

@article{Zgarbov2011,
  title = {Refinement of the Cornell et al. Nucleic Acids Force Field Based on Reference Quantum Chemical Calculations of Glycosidic Torsion Profiles},
  volume = {7},
  ISSN = {1549-9626},
  number = {9},
  journal = {Journal of Chemical Theory and Computation},
  publisher = {American Chemical Society (ACS)},
  author = {Zgarbová,  Marie and Otyepka,  Michal and Šponer,  Jiří and Mládek,  Arnošt and Banáš,  Pavel and Cheatham,  Thomas E. and Jurečka,  Petr},
  year = {2011},
  month = Aug,
  pages = {2886–2902}
}

@article{LindorffLarsen2010,
  title = {Improved side‐chain torsion potentials for the Amber ff99SB protein force field},
  volume = {78},
  ISSN = {1097-0134},
  number = {8},
  journal = {Proteins: Structure,  Function,  and Bioinformatics},
  publisher = {Wiley},
  author = {Lindorff‐Larsen,  Kresten and Piana,  Stefano and Palmo,  Kim and Maragakis,  Paul and Klepeis,  John L. and Dror,  Ron O. and Shaw,  David E.},
  year = {2010},
  month = Apr,
  pages = {1950–1958}
}

@article{tensorfield,
  title={Tensor field networks: Rotation-and translation-equivariant neural networks for 3d point clouds},
  author={Thomas, Nathaniel and Smidt, Tess and Kearnes, Steven and Yang, Lusann and Li, Li and Kohlhoff, Kai and Riley, Patrick},
  journal={arXiv preprint arXiv:1802.08219},
  year={2018}
}

@article{fuchs2020se,
  title={SE(3)-transformers: 3d roto-translation equivariant attention networks},
  author={Fuchs, Fabian and Worrall, Daniel and Fischer, Volker and Welling, Max},
  journal={Advances in Neural Information Processing Systems},
  volume={33},
  pages={1970--1981},
  year={2020}
}

@article{Cornell1996,
  title = {A Second Generation Force Field for the Simulation of Proteins,  Nucleic Acids,  and Organic Molecules},
  volume = {117},
  ISSN = {1520-5126},
  number = {19},
  journal = {Journal of the American Chemical Society},
  publisher = {American Chemical Society (ACS)},
  author = {Cornell,  Wendy D. and Cieplak,  Piotr and Bayly,  Christopher I. and Gould,  Ian R. and Merz,  Kenneth M. and Ferguson,  David M. and Spellmeyer,  David C. and Fox,  Thomas and Caldwell,  James W. and Kollman,  Peter A.},
  year = {1995},
  month = May,
  pages = {5179–5197}
}

@article{
  wu2025seset,
  title={{SE}3Set: Harnessing Equivariant Hypergraph Neural Networks for Molecular Representation Learning},
  author={Hongfei Wu and Lijun Wu and Guoqing Liu and Zhirong Liu and Bin Shao and Zun Wang},
  journal={Transactions on Machine Learning Research},
  issn={2835-8856},
  year={2025},
  note={}
}


\end{document}